\documentclass[letterpaper]{article}
\usepackage[preprint]{aaai2027}
\usepackage[hyphens]{url}
\usepackage{graphicx}
\usepackage{amsmath,amssymb}
\usepackage{amsthm}
\usepackage{multirow}
\usepackage{pifont}
\usepackage{xcolor}
\newtheorem{theorem}{Theorem}
\newtheorem{remark}{Remark}
\newtheorem{proposition}{Proposition}
\newtheorem{lemma}{Lemma}
\newtheorem*{propositionA}{Proposition 1}
\newtheorem*{theoremA}{Theorem 1}
\usepackage{cleveref}
\usepackage{natbib}
\usepackage{caption}
\newcommand{\cmark}{\textcolor{green!52!black}{\ding{51}}}
\newcommand{\xmark}{\textcolor{red!80!black}{\ding{55}}}
\definecolor{amber}{RGB}{155,103,25}
\definecolor{mcpurple}{RGB}{110,104,192}
\definecolor{nmdgreen}{RGB}{34,130,93}
\definecolor{greedyred}{RGB}{203,68,67}

\usepackage{booktabs}
\usepackage{algorithm}
\usepackage{algorithmic}
\usepackage{adjustbox}
\newcommand{\gain}[1]{{\scriptsize\textcolor{red}{$+$#1}}}

\title{Numerical Marginal Decoding for Video Temporal Grounding}
\author {
    Ao Li\textsuperscript{\rm 1},
    Yongxin Ge\textsuperscript{\rm 1}\corresponding,
    Huijun Liu\textsuperscript{\rm 2},
    Wenshi Li\textsuperscript{\rm 1},
    Heng Zhao\textsuperscript{\rm 3},
    Joey Tianyi Zhou\textsuperscript{\rm 3,\rm 4}
}
\affiliations {
    \textsuperscript{\rm 1}School of Big Data and Software Engineering, Chongqing University, Chongqing, China\\
    \textsuperscript{\rm 2}College of Computer Science, Chongqing University, Chongqing, China\\
    \textsuperscript{\rm 3}Institute of Advanced Intelligence and Computing, Agency for Science, Technology and Research (A*STAR), Singapore\\
    \textsuperscript{\rm 4}Singapore Management University, Singapore\\
    \{li\_ao, yongxinge, lhjlcr, wenshili\}@cqu.edu.cn, zhao\_heng@a-star.edu.sg, tyzhou@smu.edu.sg
}
\begin{document}

\maketitle

\begin{abstract}
    Multimodal large language models (MLLMs) generate timestamps for video temporal grounding as discrete token sequences and decode them greedily to maximize token-level likelihood. Yet temporal grounding necessitates continuous numerical timestamps, and token sequences that yield numerically close timestamps can differ entirely, so the maximum-likelihood sequence need not yield the best temporal localization. The probabilities assigned to these token sequences implicitly define a distribution over temporal intervals. Greedy decoding collapses this distribution to a single point, but Bayesian decision theory shows that under graded overlap evaluation, the optimal prediction depends on its full shape, not merely its mode. Though this marginal distribution has no closed form, it can be estimated from the model itself via importance sampling with provable convergence. Accordingly, we propose Numerical Marginal Decoding (NuMD), a training-free framework that estimates the marginal through constrained sampling with importance correction, and minimizes Bayes risk to approximate the Bayes-optimal prediction. Experiments on five benchmarks show consistent gains over greedy decoding, suggesting that the gap between greedy decoding and the optimum is largely structural rather than specific to one model, and the lost distributional information can be recovered at decoding time without model modification.
\end{abstract}

\section{Introduction}

Video temporal grounding (VTG) aims to localize a temporal segment in an untrimmed video that semantically corresponds to a given natural language query \cite{MLLM_VTG_Survey_2026}. The task serves as a key capability for video question answering, video-based dialogue, and other video-language applications \cite{VTG_Survey_2023}. While VTG has been studied under diverse formulations, the adoption of multimodal large language models (MLLMs) has shifted the dominant paradigm toward conditional text generation \cite{MLLM_VTG_Survey_2026}, in which the model receives video frames and a textual query as input and autoregressively produces numerical timestamps as sequences of discrete tokens via next-token prediction.

\begin{figure}[t]
    \centering
    \includegraphics[width=\linewidth]{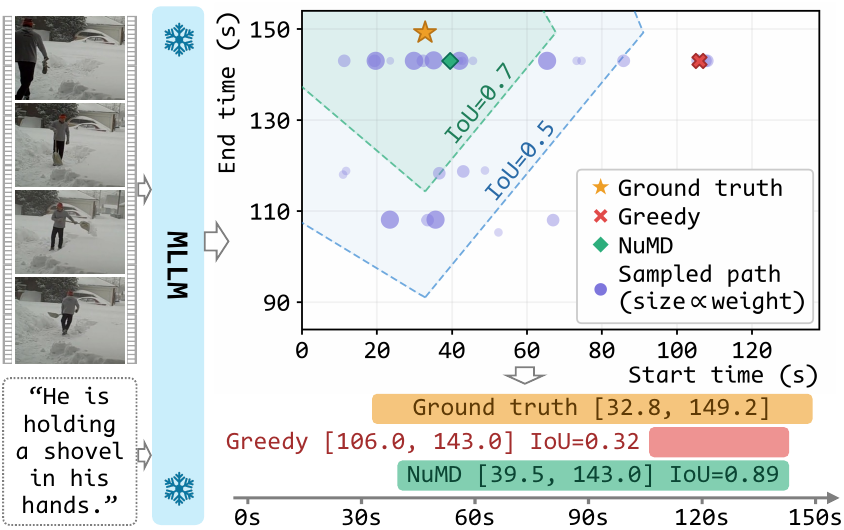}
    \caption{Suboptimality of greedy decoding and comparison with Numerical Marginal Decoding. Greedy decoding selects the highest-likelihood sequence but yields a suboptimal prediction (\textcolor{greedyred}{$\times$}). NuMD implicitly reconstructs the model's output distribution through importance-weighted Monte Carlo sampling (\textcolor{mcpurple}{$\bullet$}), then aggregates them via minimum Bayes risk decoding to find the interval (\textcolor{nmdgreen}{$\blacklozenge$}) that maximizes expected IoU, closely matching the ground truth (\textcolor{amber}{$\bigstar$}).}
    \label{fig:motivation}
\end{figure}

Advances in temporal token representations~\cite{Seq2Time}, temporally-aware visual encoders~\cite{yuan2025videorefer}, multi-scale frame sampling~\cite{hu2025m}, and large-scale instruction tuning~\cite{Unitime} have improved localization accuracy, yet at inference time virtually all methods obtain the final prediction via greedy decoding. What has received little attention is that the autoregressive process defines far more than a single output \cite{Semantic_Energy}. At each generation step, the model defines a conditional distribution over its vocabulary, and composing step-level distributions yields a joint distribution over all possible responses. Since each response encodes a pair of numerical timestamps, this sequence-level distribution induces a distribution over temporal intervals. Greedy decoding collapses this distribution to a single point, retaining only the highest-probability sequence and discarding the remaining probability mass, which encodes alternative temporal hypotheses. \Cref{fig:motivation} illustrates this loss on a single example, where the greedy prediction falls far from the ground truth, while the sampled paths spread widely over the timeline, some near the ground truth and others as far off as the greedy one. The samples jointly trace out the distribution over intervals that greedy decoding discards, however, and aggregating them recovers a prediction much closer to the ground truth than the greedy one.

The numerical nature of temporal grounding compounds this problem. The task is evaluated by continuous interval overlap, yet greedy decoding selects tokens by likelihood at each step, with no mechanism to assess the numerical value they jointly produce. Consequently, the most probable token sequence, once parsed, need not yield the numerically best timestamp pair. This mismatch extends beyond any single sequence in two ways. First, the mapping from token sequences to temporal intervals is many-to-one, as multiple distinct sequences can parse to the same or nearby timestamp pairs. The probability of an interval is therefore a marginal over all sequences that realize it, and token-level argmax does not recover this marginal, so the most probable \emph{sequence} need not correspond to the most probable \emph{interval}. Second, overlap-based evaluation awards partial credit to nearby predictions. Bayesian decision theory shows that under such graded evaluation, the optimal prediction maximizes expected overlap over the entire distribution rather than selecting its mode, so the best prediction depends on the full shape of the marginal distribution, not merely its peak. Both issues stem from the gap between token-level discrete decoding and continuous interval-level evaluation, a gap that is largely structural rather than model-specific~\cite{DisTime} and that advances in architecture and training need not close on their own. Closing it requires recovering the distributional information that greedy decoding discards, yet whether such recovery can be carried out systematically for continuous interval-valued outputs remains largely unexplored.

Since the suboptimality originates in the decoding procedure, the information needed for a better prediction is already present in the learned distributions~\cite{Li_MM_2026}. The implicit distribution over temporal intervals has no closed form, but the same autoregressive process that defines it also provides a natural sampling mechanism~\cite{Theoretical_Guarantees}. We exploit this mechanism by drawing multiple decoding paths and correcting for the bias introduced by temperature-based sampling through importance weighting, which yields a Monte Carlo estimate of the expected overlap. We show that this estimate converges uniformly to the true expected overlap, so a moderate number of paths suffices.

Motivated by this analysis, we propose Numerical Marginal Decoding (NuMD), a training-free decoding framework that recovers the distributional information discarded by greedy decoding. NuMD constrains sampling to a numerical token subset so that every sampled path encodes a valid timestamp pair. To correct for the bias that temperature-based sampling introduces relative to the model's native distribution, each path receives an importance weight. The weighted samples are then aggregated through Bayes-risk minimization, which selects the prediction that maximizes expected overlap rather than token-level likelihood. When no samples are drawn, the sample set reduces to the greedy path alone and the framework recovers the greedy output up to grid resolution, so NuMD strictly generalizes greedy decoding. Because it operates entirely at decoding time, NuMD requires no additional parameters or training and applies to existing MLLMs without modification.

In summary, our contributions are as follows:
\begin{itemize}
    \item From a Bayesian decision-theoretic perspective, we establish when and why greedy decoding is suboptimal under graded overlap evaluation, and prove that the expected overlap can be estimated via importance sampling with uniform convergence guarantees.
    \item We propose Numerical Marginal Decoding (NuMD), a training-free decoding framework that replaces token-level likelihood maximization with Bayes-risk minimization over expected overlap.
    \item Experiments on five temporal grounding benchmarks show that NuMD consistently improves over greedy decoding, indicating that recovering distributional information at decoding time complements model-side advances.
\end{itemize}

\begin{figure*}[t]
    \centering
    \includegraphics[width=\textwidth]{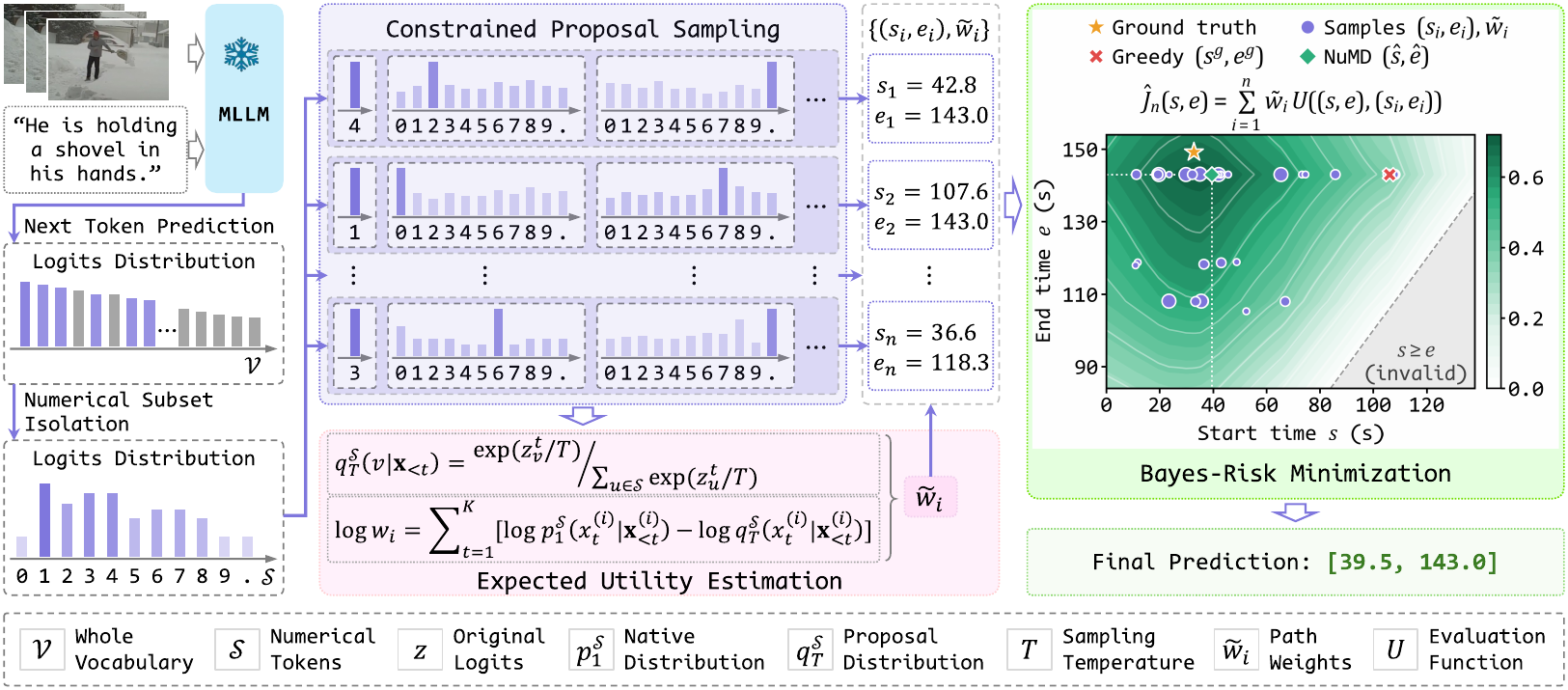}
    \caption{Overview of Numerical Marginal Decoding. From a frozen MLLM, NuMD samples decoding paths constrained to numerical tokens, weights the resulting intervals via importance sampling, and selects the final prediction by minimizing the Bayes risk over the estimated utility surface, recovering the distributional information that greedy decoding discards.}
    \label{fig:method}
\end{figure*}

\section{Related Work}

\textbf{Video Temporal Grounding.} Early approaches to video temporal grounding~\cite{MLLM_VTG_Survey_2026} span propose-and-rank pipelines, direct boundary regression from cross-modal features, and span-based extraction over a discretized temporal axis~\cite{Li_MM_2024,Li_TCSVT_2026}. With the widespread adoption of MLLMs, the field has converged on conditional text generation as its primary formulation~\cite{VTG_LLM,Luo_TIP_2026}. One line of work designs specialized temporal representations, including temporal token vocabularies~\cite{Seq2Time} and temporally-aware visual encoders~\cite{yuan2025videorefer}. Another focuses on training strategies, from large-scale instruction tuning~\cite{Unitime} and multi-scale frame sampling~\cite{hu2025m} to reinforcement learning with IoU-based rewards~\cite{Time_R1,TempR1}. A third direction bypasses task-specific training, leveraging general-purpose MLLMs whose native temporal encodings already support grounding~\cite{Qwen35Omni_2026}. An orthogonal effort addresses the discrete--continuous mismatch from the training side by representing temporal outputs as distributions~\cite{DisTime}, yet the decoding procedure itself remains standard. Nearly all of these methods collapse the output distribution to a single point estimate through greedy decoding, a shared default that has received little scrutiny and that our work targets.

\noindent\textbf{Decoding Strategies for MLLMs.} Among single-path methods, greedy decoding and beam search are the standard, while stochastic alternatives such as nucleus sampling and temperature scaling increase diversity without optimizing any downstream metric. Constrained decoding \cite{dong2025xgrammar} ensures structural validity by masking tokens that violate format rules, a strategy NuMD adopts to restrict sampling to valid numerical tokens.

Aggregating multiple samples recovers information that any single path discards. Minimum Bayes Risk (MBR) decoding \cite{Theoretical_Guarantees} scores each hypothesis against the others under a utility function and returns the highest-scoring one. Self-consistency \cite{TIP_Luo2026} samples diverse reasoning chains and returns the most frequent answer, while Best-of-N sampling ranks candidates by a learned reward. These strategies confirm the value of the discarded distribution. Majority voting and pointwise scoring compare candidates by exact match or score them independently, discarding the graded overlap by which temporal grounding is evaluated. NuMD instead builds on MBR and brings it to numerical timestamp generation, where many token sequences parse to one interval, the utility is interval IoU, and the prediction is searched over a continuous grid.

\section{Methodology}

\subsection{Formulation}
\label{sec:formulation}

Given an untrimmed video $V$ and a natural language query $Q$, video temporal grounding aims to predict the temporal interval that best corresponds to $Q$ within $V$. Under the MLLM paradigm, the model autoregressively produces a token sequence $\mathbf{x} = (x_1, \dots, x_L)$. At each step $t$, it defines a distribution over the vocabulary $\mathcal{V}$,
\begin{equation}
    p_\theta(x_t \mid \mathbf{x}_{<t}, V, Q),
\end{equation}
and the joint probability of a sequence factorizes as
\begin{equation}
    p_\theta(\mathbf{x} \mid V, Q)
    = \prod_{t=1}^{L} p_\theta(x_t \mid \mathbf{x}_{<t}, V, Q).
\end{equation}

The task, however, evaluates the output as a temporal interval, not a token sequence. Let $\mathcal{X} \subset \mathcal{V}^{*}$ denote the set of token sequences that encode syntactically valid timestamp pairs. A parsing function $f\colon \mathcal{X} \to \mathbb{R}^2$ maps each sequence to a timestamp pair $f(\mathbf{x}) = (s, e)$. Through $f$, the sequence distribution induces a distribution over intervals,
\begin{equation}
    p_\theta(s, e \mid V, Q)
    = \!\!\!\sum_{\mathbf{x} \in \mathcal{X}\,:\,f(\mathbf{x})=(s,e)}
    \!\!\! p_\theta(\mathbf{x} \mid V, Q).
    \label{eq:implicit_dist}
\end{equation}
We refer to $p_\theta(s, e \mid V, Q)$ as the \emph{implicit temporal distribution}. Two properties of this distribution drive our analysis. First, $f$ is many-to-one, so the probability of an interval is the \emph{marginal} over all sequences realizing it, and the sequence-level mode may therefore differ from the interval-level mode. Second, the summation in \Cref{eq:implicit_dist} ranges over an exponentially large set, so the distribution admits no closed-form expression and cannot be evaluated pointwise.

Against these properties, greedy decoding selects the most probable token at each step,
\begin{equation}
    x_t^g = \arg\max_{v \in \mathcal{V}} \;
    p_\theta(v \mid \mathbf{x}_{<t}^g, V, Q),
    \label{eq:greedy}
\end{equation}
producing a single sequence $\mathbf{x}^g$ whose image $(s^g, e^g) = f(\mathbf{x}^g)$ serves as the temporal prediction. This output approximates the sequence-level argmax, which, by the many-to-one property above, need not coincide even with the mode of the implicit temporal distribution, let alone with the optimal prediction under the task's evaluation, and all probability mass beyond this single point is discarded.

Whether this loss matters depends on how the task evaluates predictions. Temporal grounding is evaluated by graded interval overlap. Let $U\colon \mathbb{R}^2 \times \mathbb{R}^2 \to [0, 1]$ denote an evaluation function with $U(\mathbf{a}, \mathbf{b}) = 1$ iff $\mathbf{a} = \mathbf{b}$ and $U(\mathbf{a}, \mathbf{b}) \in [0,1)$ otherwise, as instantiated by IoU on intervals of positive length, with degenerate pairs ($s \geq e$) receiving zero utility by convention. The thresholded metrics R1@$\theta$ award full credit to any overlap above the threshold and thus fall outside this definition, so we optimize IoU as their smooth surrogate. The Bayes-optimal prediction under $U$ is
\begin{equation}
    (s^*, e^*) = \arg\max_{(s,e)} \;
    \mathbb{E}_{(s', e') \sim p_\theta}\!\left[
        U\big((s, e),\, (s', e')\big) \right].
    \label{eq:bayes_optimal}
\end{equation}
We next ask whether $(s^g, e^g)$ coincides with $(s^*, e^*)$ and whether any gap can be closed using the implicit distribution.

\subsection{Theoretical Analysis}
\label{sec:theory}

\paragraph{Bayes-risk analysis of greedy decoding.}

Greedy decoding approximates the maximum-a-posteriori (MAP) sequence by selecting the highest-probability token at each step. For tasks evaluated by exact-match correctness, MAP is the Bayes-optimal target, so the only error greedy decoding incurs is search error. Temporal grounding breaks this alignment in two ways. The prediction is evaluated as a parsed interval rather than a token sequence, and the evaluation awards graded credit through overlap, satisfying
\begin{equation}
    U(\mathbf{a}, \mathbf{b}) > 0
    \quad \text{for some } \mathbf{a} \neq \mathbf{b},
    \label{eq:partial_credit}
\end{equation}
whereas exact match assigns zero credit to any $\mathbf{a} \neq \mathbf{b}$.

Bayesian decision theory makes this mismatch precise, as the Bayes-optimal prediction maximizes the expected utility $J(s,e) = \mathbb{E}_{(s',e') \sim p}[U((s,e),(s',e'))]$. Under exact-match evaluation, $J$ reduces to $p(s,e)$ and is maximized by the MAP estimate. When \Cref{eq:partial_credit} holds, $J$ integrates contributions from all intervals in the support of $p$ that overlap with $(s,e)$, so its maximizer depends on the shape of $p$ beyond its peak. This divergence between MAP and Bayes-optimal predictions under graded loss is classical~\cite{degroot2004optimal}. To see it concretely in temporal grounding, consider a distribution $p$ supported on two disjoint regions $A$ and $B$ in $\Omega$, with $A$ carrying slightly more mass. The MAP estimate lies in $A$ and collects credit only from $A$, while a prediction between $A$ and $B$ collects partial credit from both and can achieve higher expected utility when the separation is moderate relative to the decay of $U$.
\begin{proposition}
    \label{prop:suboptimality}
    Let $\Omega = [0, D]^2$ for some $D > 0$, and let
    $U\colon \Omega \times \Omega \to [0,1]$ be continuous in its
    first argument, satisfying
    \emph{(a)}~$U(\mathbf{a},\mathbf{b}) = 1$ iff\,
    $\mathbf{a}=\mathbf{b}$, and
    \emph{(b)}~$U(\mathbf{a},\mathbf{b}) > 0$ for some
    $\mathbf{a} \neq \mathbf{b}$. Define
    \[
        J(s,e) \;=\; \mathbb{E}_{(s',e') \sim p}\!\left[\,
            U\!\left((s,e),\,(s',e')\right)\right]
    \]
    and $(s^*,e^*) = \arg\max_{(s,e) \in \Omega} J(s,e)$. Then:
    \begin{enumerate}
        \item[\emph{(i)}] For any $U$ satisfying \emph{(a)} and
              \emph{(b)}, there exists a distribution $p$ on $\Omega$
              with unique mode\, $\mathbf{m}$ such that
              $(s^*,e^*) \neq \mathbf{m}$.
        \item[\emph{(ii)}] If $p$ is a point mass at $\mathbf{m}$,
              then $(s^*,e^*) = \mathbf{m}$ for every $U$
              satisfying \emph{(a)}.
    \end{enumerate}
\end{proposition}

Part~(i) follows from a construction that formalizes the two-interval picture above. Part~(ii) identifies the only structural guarantee of optimality. When $p$ collapses to a point, condition~(a) ensures that $J$ is maximized at $\mathbf{m}$, and outside this degenerate case no such guarantee holds. The gap $J(s^*,e^*) - J(\mathbf{m})$ quantifies this suboptimality, which concerns the optimization target rather than the search procedure, so the prediction would remain suboptimal even if greedy decoding recovered the MAP sequence exactly, and in practice step-wise argmax does not even recover the global MAP~\cite{meister2020beam}.

\paragraph{Monte Carlo approximation of the expected utility.}

Since the MAP estimate is not the correct target, the expected utility $J(s,e)$ must be approximated directly. Exact computation requires an intractable sum over the support of $p_\theta$, but the autoregressive process that defines $p_\theta$ provides a built-in sampler, so $J$ can be estimated by Monte Carlo.

We restrict sampling at each step to the subset $\mathcal{S} \subset \mathcal{V}$ of valid numerical tokens and renormalize accordingly. Composing these restricted conditionals yields a distribution over parseable sequences, and we write $p_1^{\mathcal{S}}$ for the induced distribution over timestamp pairs at the native temperature $T\!=\!1$,
\begin{equation}
    p_1^{\mathcal{S}}(s,e) \;=\!\!\!
    \sum_{\substack{\mathbf{x} \in \mathcal{X}:\\ f(\mathbf{x})=(s,e)}}
    \prod_{t=1}^{L}
    \frac{p_\theta(x_t \mid \mathbf{x}_{<t}, V, Q)
        \cdot \mathbf{1}[x_t \in \mathcal{S}]}
    {\sum_{v \in \mathcal{S}}
        p_\theta(v \mid \mathbf{x}_{<t}, V, Q)}.
    \label{eq:p1s_def}
\end{equation}
This approximates $p_\theta$ of \Cref{eq:implicit_dist} and is tight when the model concentrates its probability mass on $\mathcal{S}$ at timestamp positions, a condition we verify empirically. In practice, we draw samples from a proposal distribution $q_T^{\mathcal{S}}$ whose support covers that of $p_1^{\mathcal{S}}$, constructed via temperature-tempered conditionals. This introduces a discrepancy that importance reweighting~\cite{hesterberg1995weighted} corrects by assigning each sample $(s_i, e_i)$ a weight $w_i \propto p_1^{\mathcal{S}}(s_i,e_i) / q_T^{\mathcal{S}}(s_i,e_i)$. The reweighted samples form an estimator of $J$,
\begin{equation}
    \hat{J}_n(s,e) = \sum_{i=1}^{n} \tilde{w}_i\,
    U\!\left((s,e),\,(s_i,e_i)\right),
    \label{eq:is_estimator}
\end{equation}
with self-normalized weights $\tilde{w}_i = w_i / \sum_j w_j$.

\begin{theorem}
    \label{thm:recovery}
    Let $\Omega = [0,D]^2$, let $\mathcal{S}$ be finite, and let
    decoded numerical suffixes have bounded length. Let
    $\{(s_i,e_i)\}_{i=1}^n
        \!\overset{\mathrm{i.i.d.}}{\sim}\! q_T^{\mathcal{S}}$ with
    $\mathrm{supp}(p_1^{\mathcal{S}})
        \!\subseteq\! \mathrm{supp}(q_T^{\mathcal{S}})$, and let
    $w_i = p_1^{\mathcal{S}}(s_i,e_i) / q_T^{\mathcal{S}}(s_i,e_i)$. Let $U$ be
    Lipschitz continuous in its first argument on $\Omega$, and let
    $\hat{J}_n$ be as in \Cref{eq:is_estimator}, with
    $J(s,e) = \mathbb{E}_{(s',e') \sim p_1^{\mathcal{S}}}
        [U((s,e),(s',e'))]$. Then:
    \begin{enumerate}
        \item[\emph{(i)}] $\hat{J}_n \to J$ uniformly on $\Omega$
              almost surely as $n \to \infty$.
        \item[\emph{(ii)}] If $J$ has a unique maximizer
              $(s^*,e^*)$, then
              $\arg\max \hat{J}_n \to (s^*,e^*)$ almost surely.
    \end{enumerate}
\end{theorem}

All conditions hold in our setting, since a finite $\mathcal{S}$ with bounded suffix length yields finitely many parseable sequences and hence bounded weights $w_i \leq W$, any temperature $T > 0$ ensures support inclusion, and the IoU utility is Lipschitz continuous on $\Omega$ under the degenerate-pair convention above. Thresholded recall metrics are not Lipschitz, so NuMD optimizes IoU as a smooth surrogate for them. Standard concentration for self-normalized importance sampling~\cite{agapiou2017importance} gives $\|\hat{J}_n - J\|_\infty = O_p(W/\sqrt{n})$, so a moderate number of samples yields a controlled approximation, with the practical rate governed by the effective sample size $n_{\mathrm{eff}} = (\sum_i w_i)^2 / \sum_i w_i^2$.

\subsection{Numerical Marginal Decoding}
\label{sec:nmd}

As shown in \Cref{fig:method}, NuMD operates in three stages: it samples decoding paths from a constrained proposal built on a shared prefix, estimates the expected utility via importance weighting, and selects the prediction that maximizes the estimated expected utility over a continuous grid.
\paragraph{Constrained proposal sampling.}

NuMD first decodes greedily until the model's unconstrained argmax emits its first digit token. All tokens preceding this point form a shared prefix whose key-value cache is computed once and reused by all paths. If no digit token appears within a fixed budget, NuMD returns the greedy output. From the branch point, $n$ paths are sampled independently. At each step, a token is drawn from the model's conditional distribution restricted to the numerical subset $\mathcal{S} \subset \mathcal{V}$ and tempered by $T$,
\begin{equation}
    q_T^{\mathcal{S}}(v \mid \mathbf{x}_{<t})
    = \frac{\exp(z_v^t / T)}
    {\sum_{u \in \mathcal{S}} \exp(z_u^t / T)},
    \quad v \in \mathcal{S},
    \label{eq:proposal}
\end{equation}
where $z_v^t$ denotes the logit for token $v$ at step $t$. A path terminates when the model's \emph{unconstrained} argmax exits the allowed set, so the extent of the numeric region is decided by the model rather than by a hand-crafted rule. Each additional path therefore costs only its short numerical suffix. NuMD also retains the greedy continuation as one additional path, so the greedy candidate always competes in the aggregation; whenever NuMD does not engage or no sampled path parses, it returns the greedy output outright.

\paragraph{Expected utility estimation.}

The sampled paths must be converted into a consistent estimate of the expected utility. When $T \neq 1$, the proposal $q_T^{\mathcal{S}}$ departs from the model's native restricted distribution $p_1^{\mathcal{S}}$ and the samples must be corrected. NuMD accumulates weights at the sequence level, where both path distributions factorize autoregressively over $\mathcal{S}$, so the log-weight of each path decomposes into a sum of per-step log-ratios over the $K$ tokens of its numerical suffix,
\begin{equation}
    \log w_i = \sum_{t=1}^{K} \left[
        \log p_1^{\mathcal{S}}\!\left(x_t^{(i)} \mid
        \mathbf{x}_{<t}^{(i)}\right)
        - \log q_T^{\mathcal{S}}\!\left(x_t^{(i)} \mid
        \mathbf{x}_{<t}^{(i)}\right)\right].
    \label{eq:is_weight}
\end{equation}
Since the per-step logits are available only during the forward pass, these ratios are accumulated during sampling. These sequence-level weights differ from the interval-level ratios of \Cref{thm:recovery} whenever several spellings realize one interval, but yield an equally valid estimator. When $T = 1$, the weights are uniform and the estimator reduces to plain Monte Carlo.

To stabilize the estimator at moderate $n$, log-weights are truncated at their median plus a constant $c$~\cite{ATR_UAP_2026} (truncated importance sampling~\cite{ionides2008truncated}), which prevents a single rare path from dominating and trades a small bias for a substantial variance reduction. Each completed path is parsed into an interval $(s_i, e_i)$. In the rare event that no path parses, NuMD returns the greedy output. Self-normalizing the surviving weights yields the estimate $\hat{J}_n$ of \Cref{eq:is_estimator}.

\paragraph{Bayes-risk minimization.}

Given the estimated score function $\hat{J}_n$, NuMD selects the prediction that maximizes it,
\begin{equation}
    (\hat{s},\, \hat{e})
    = \arg\max_{(s,e) \in \mathcal{G}}\; \hat{J}_n(s,e),
    \label{eq:aggregation}
\end{equation}
where $\mathcal{G}$ is a uniform 2D grid from the earliest sampled start time to the video duration. Throughout, the utility is $U = \mathrm{IoU}$, which satisfies the Lipschitz condition of \Cref{thm:recovery} and is a smooth surrogate for the thresholded R1 metrics.

This formulation is an instance of minimum Bayes risk decoding~\cite{Theoretical_Guarantees}, adapted to the continuous interval-valued output space of temporal grounding. The sampled paths estimate the expected utility, while the prediction is searched over the continuous grid, since the Bayes-optimal interval may lie between values the model can directly produce. A weighted average of the sampled endpoints would be simpler, but it presumes a linear relationship between timestamp proximity and evaluation quality that overlap metrics do not satisfy. Since $\hat{J}_n$ is Lipschitz (\Cref{thm:recovery}), a grid of moderate resolution suffices.

NuMD moreover generalizes greedy decoding, since when $n = 0$ the sample set reduces to the greedy interval alone, so $\hat{J}_n(s,e) = U((s,e),(s^g,e^g))$ is uniquely maximized over $\Omega$ at $(s^g, e^g)$ and \Cref{eq:aggregation} recovers the greedy prediction up to grid resolution.

\begin{table*}[t]
    \centering
    \fontsize{8}{9.5}\selectfont
    \setlength{\tabcolsep}{2.48pt}
    \begin{tabular}{@{}lcc cccc cccc cccc@{}}
        \toprule
        \multirow{2}{*}[-0.5ex]{\textbf{Method}} & \multirow{2}{*}[-0.5ex]{\textbf{Size}} & \multirow{2}{*}[-0.5ex]{\textbf{TF}} & \multicolumn{4}{c}{\textbf{Charades-STA}} & \multicolumn{4}{c}{\textbf{ActivityNet Captions}} & \multicolumn{4}{c}{\textbf{TACoS}}                                                                                                                                                                                                                                                                                                          \\
        \cmidrule(lr){4-7}\cmidrule(lr){8-11}\cmidrule(l){12-15}
                                                 &                                        &                                      & \textbf{R1@0.3}                           & \textbf{R1@0.5}                                   & \textbf{R1@0.7}                    & \textbf{mIoU}                  & \textbf{R1@0.3}                & \textbf{R1@0.5}                & \textbf{R1@0.7}                & \textbf{mIoU}                  & \textbf{R1@0.3}                & \textbf{R1@0.5}                & \textbf{R1@0.7}                & \textbf{mIoU}                  \\
        \midrule
        VTG-LLM~\cite{VTG_LLM}                   & 7B                                     & \xmark                               & -                                         & 33.8                                              & 15.7                               & -                              & -                              & -                              & -                              & -                              & -                              & -                              & -                              & -                              \\
        Time-R1~\cite{Time_R1}                   & 7B                                     & \xmark                               & 78.1                                      & 60.8                                              & 35.3                               & -                              & 58.6                           & 39.0                           & 21.4                           & -                              & -                              & -                              & -                              & -                              \\
        UniTime~\cite{Unitime}                   & 7B                                     & \xmark                               & -                                         & 59.0                                              & 31.8                               & 52.1                           & -                              & 22.7                           & 14.1                           & 27.3                           & 50.0                           & 31.5                           & -                              & 33.3                           \\
        ED-VTG~\cite{ED-VTG}                     & 7B                                     & \xmark                               & 59.5                                      & 39.3                                              & 19.8                               & 40.2                           & 52.1                           & 33.1                           & 16.0                           & 35.2                           & 46.0                           & 31.5                           & 15.8                           & 32.4                           \\
        Seq2Time~\cite{Seq2Time}                 & 7B                                     & \xmark                               & -                                         & 31.2                                              & 13.7                               & -                              & -                              & -                              & -                              & -                              & -                              & -                              & -                              & -                              \\
        TRACE~\cite{TRACE}                       & 7B                                     & \xmark                               & -                                         & 40.3                                              & 19.4                               & -                              & -                              & 37.7                           & 24.0                           & 39.0                           & -                              & -                              & -                              & -                              \\
        VideoMind~\cite{VideoMind}               & 7B                                     & \xmark                               & 73.5                                      & 59.1                                              & 31.2                               & 50.2                           & 48.4                           & 20.3                           & 15.7                           & 33.3                           & 49.5                           & 36.2                           & 21.4                           & 34.4                           \\
        F2G~\cite{F2G_2026}                      & 8B                                     & \xmark                               & 71.3                                      & 50.4                                              & 25.7                               & 47.2                           & 63.8                           & 46.1                           & 28.4                           & 45.7                           & -                              & -                              & -                              & -                              \\
        ViTL~\cite{ViTL_2026}                    & 7B                                     & \xmark                               & 77.7                                      & 63.5                                              & 36.3                               & 54.0                           & 55.1                           & 46.3                           & 30.0                           & 24.1                           & -                              & -                              & -                              & -                              \\
        ArrowGEV~\cite{ArrowGEV_2026}            & 7B                                     & \xmark                               & 78.0                                      & 61.6                                              & 37.2                               & 54.1                           & 58.5                           & 38.2                           & 20.3                           & 39.9                           & -                              & -                              & -                              & -                              \\
        TemporalVLM~\cite{TemporalVLM_2026}      & 7B                                     & \xmark                               & -                                         & 30.1                                              & 13.2                               & -                              & -                              & -                              & -                              & -                              & -                              & -                              & -                              & -                              \\
        GroundVTS~\cite{GroundVTS}               & 7B                                     & \xmark                               & 71.5                                      & 57.5                                              & 34.2                               & 50.1                           & 51.3                           & 33.6                           & 21.4                           & 36.0                           & -                              & -                              & -                              & -                              \\
        TimeLens~\cite{TimeLens}                 & 7B                                     & \xmark                               & 70.5                                      & 55.6                                              & 28.4                               & 48.8                           & 62.8                           & \textbf{51.0}                  & \textbf{32.6}                  & 46.2                           & -                              & -                              & -                              & -                              \\
        OmniVTG~\cite{OmniVTG}                   & 7B                                     & \xmark                               & 78.3                                      & 63.2                                              & 37.0                               & -                              & 60.3                           & 39.8                           & 21.4                           & -                              & -                              & -                              & -                              & -                              \\
        TempR1~\cite{TempR1}                     & 7B                                     & \xmark                               & 83.2                                      & 72.7                                              & 51.2                               & 61.4                           & 47.6                           & 28.9                           & 14.0                           & 32.2                           & -                              & -                              & -                              & -                              \\
        A.I.R~\cite{AIR_2026}                    & 7B                                     & \cmark                               & 59.5                                      & 39.5                                              & 18.0                               & 38.8                           & -                              & -                              & -                              & -                              & -                              & -                              & -                              & -                              \\
        \midrule
        Qwen3.5 (Baseline)                       & 4B                                     & \cmark                               & 83.8                                      & 71.3                                              & 50.8                               & 61.8                           & 59.1                           & 42.4                           & 27.4                           & 43.8                           & 47.0                           & 36.5                           & 25.9                           & 35.3                           \\
        Qwen3.5 + NuMD (Ours)                    & 4B                                     & \cmark                               & \textbf{85.5}                             & \textbf{74.5}                                     & \textbf{52.6}                      & \textbf{63.7}                  & \textbf{68.2}                  & 49.6                           & 31.1                           & \textbf{49.2}                  & \textbf{54.9}                  & \textbf{42.3}                  & \textbf{28.6}                  & \textbf{40.0}                  \\
        Abs. Improvement                         &                                        &                                      & \textcolor{red!85!black}{+1.7}            & \textcolor{red!85!black}{+3.2}                    & \textcolor{red!85!black}{+1.8}     & \textcolor{red!85!black}{+1.9} & \textcolor{red!85!black}{+9.1} & \textcolor{red!85!black}{+7.2} & \textcolor{red!85!black}{+3.7} & \textcolor{red!85!black}{+5.4} & \textcolor{red!85!black}{+7.9} & \textcolor{red!85!black}{+5.8} & \textcolor{red!85!black}{+2.7} & \textcolor{red!85!black}{+4.7} \\
        \bottomrule
    \end{tabular}
    \caption{Comparison with state-of-the-art methods on Charades-STA, ActivityNet Captions, and TACoS. ``TF'' indicates whether the method is training-free for temporal grounding, and ``-'' denotes results not reported in the original paper.}
    \label{tab:sota_main}
\end{table*}

\section{Experiments}

\subsection{Experimental Settings}

\textbf{Datasets.} We evaluate NuMD on five temporal grounding benchmarks spanning diverse video domains, durations, and annotation densities: ActivityNet Captions \cite{ActivityNet_Captions}, Charades-STA \cite{Charades_STA}, TACoS \cite{TACoS}, Ego4D-NLQ \cite{Ego4D}, and QVHighlights \cite{QVHighlights}.

\noindent\textbf{Evaluation Metrics.} Following standard protocol, we report Recall@1 (R1) at IoU thresholds of 0.3, 0.5, and 0.7, together with mean IoU (mIoU). NuMD optimizes expected IoU, which directly targets mIoU and serves as a smooth surrogate for the thresholded R1 metrics.

\noindent\textbf{Implementation Details.} We apply NuMD on top of Qwen3.5-4B \cite{Qwen35Omni_2026}. All videos are sampled at 2 fps, and ActivityNet frames are additionally resized to 480p. The numerical token subset $\mathcal{S}$ comprises digit tokens 0--9, the decimal point, and a small set of delimiter and connector tokens. We draw $n=32$ sampling paths and set the sampling temperature to $T=1.0$ for all datasets, validated by the sensitivity analysis in \Cref{fig:analysis}. The grid $\mathcal{G}$ has 200 points per dimension, the truncation constant is $c=1$, and numerical suffixes are capped at 24 tokens.

\subsection{Comparison with State-of-the-Art Methods}

\Cref{tab:sota_main} compares NuMD against predominantly 7B specialist models fine-tuned for temporal grounding, while NuMD runs on a 4B general-purpose MLLM without task-specific training. NuMD improves over greedy decoding on all three benchmarks and all metrics, with the largest gains on ActivityNet Captions and TACoS. On Charades-STA and TACoS, the 4B model with NuMD attains the best result in every column, raising the best published mIoU from 61.4 to 63.7 and from 34.4 to 40.0. On ActivityNet Captions it obtains the best R1@0.3 and mIoU while TimeLens remains slightly ahead at the two stricter thresholds.

On the QVHighlights validation set (\Cref{tab:comparison_with_sota_qvhlights_val}), the Qwen3.5 baseline already surpasses every published method in our comparison, yet NuMD still adds 3.0\% on R1@0.3 and 1.7\% on mIoU, so decoding-time recovery remains beneficial even when the underlying model is highly confident.

\begin{table}[t]
    \fontsize{8}{9.5}\selectfont
    \setlength{\tabcolsep}{1.42pt}
    \begin{tabular}{@{}lcc cccc@{}}
        \toprule
        \multicolumn{2}{@{}l}{\textbf{Method}\hfill\textbf{Size}} & \textbf{TF} & \textbf{R1@0.3} & \textbf{R1@0.5}                & \textbf{R1@0.7}                & \textbf{mIoU}                                                   \\
        \midrule
        UniTime~\cite{Unitime}                                    & 7B          & \xmark          & -                              & 41.0                           & 31.4                           & 43.7                           \\
        DisTime~\cite{DisTime}                                    & 7B          & \xmark          & 44.1                           & 14.9                           & -                              & -                              \\
        TimeLens~\cite{TimeLens}                                  & 7B          & \xmark          & 74.1                           & 62.7                           & 43.1                           & 56.0                           \\
        OmniVTG~\cite{OmniVTG}                                    & 7B          & \xmark          & 82.8                           & 67.0                           & 47.3                           & -                              \\
        GroundVTS~\cite{GroundVTS}                                & 7B          & \xmark          & -                              & 23.6                           & 12.3                           & -                              \\
        Moment-GPT~\cite{Moment_GPT}                              & 7B          & \cmark          & -                              & 58.9                           & 38.6                           & -                              \\
        VTimeCoT~\cite{VTimeCoT}                                  & 7B          & \cmark          & 67.5                           & 45.7                           & 25.1                           & 46.2                           \\
        \midrule
        Qwen3.5 (Baseline)                                        & 4B          & \cmark          & 83.4                           & 71.8                           & 56.7                           & 66.9                           \\
        Qwen3.5 + NuMD (Ours)                                     & 4B          & \cmark          & \textbf{86.4}                  & \textbf{72.8}                  & \textbf{57.8}                  & \textbf{68.6}                  \\
        Abs. Improvement                                          &             &                 & \textcolor{red!85!black}{+3.0} & \textcolor{red!85!black}{+1.0} & \textcolor{red!85!black}{+1.1} & \textcolor{red!85!black}{+1.7} \\
        \bottomrule
    \end{tabular}
    \caption{Comparison with state-of-the-art methods on the QVHighlights validation set. Notation follows \Cref{tab:sota_main}.}
    \label{tab:comparison_with_sota_qvhlights_val}
\end{table}

Ego4D-NLQ poses the hardest setting, as its long egocentric videos and fine-grained queries drive absolute scores low for every method (\Cref{tab:comparison_with_sota_ego4d_nlq}). Here NuMD delivers its largest relative improvement, a 29\% gain in mIoU, and it overtakes the fine-tuned UniTime on every reported metric.

Across all five benchmarks, the largest gains tend to arise where the implicit temporal distribution is most spread out, the regime in which, as \Cref{prop:suboptimality} shows, a gap between the mode and the Bayes-optimal interval can open. The gains are also not tied to one backbone, as NuMD improves every metric on Charades-STA and QVHighlights across eight additional backbones from three model families (0.8B to 27B), with the same untuned configuration. Since NuMD alters only the decoding procedure, these results indicate that recovering distributional information at inference time can complement model-side and training-side advances, yielding gains of a kind previously pursued through them.

\begin{table}[t]
    \fontsize{8}{9.5}\selectfont
    \setlength{\tabcolsep}{1.95pt}
    \begin{tabular}{@{}lcc cccc@{}}
        \toprule
        \textbf{Method}            & \textbf{Size} & \textbf{TF} & \textbf{R1@0.3}                & \textbf{R1@0.5}                & \textbf{R1@0.7}                & \textbf{mIoU}                  \\
        \midrule
        UniTime~\cite{Unitime}     & 7B            & \xmark      & 14.6                           & 7.3                            & -                              & 10.1                           \\
        VideoMind~\cite{VideoMind} & 2B            & \xmark      & 7.2                            & 3.9                            & 1.8                            & 5.3                            \\
        \midrule
        Qwen3.5 (Baseline)         & 4B            & \cmark      & 12.7                           & 8.1                            & 4.2                            & 9.1                            \\
        Qwen3.5 + NuMD (Ours)      & 4B            & \cmark      & \textbf{16.5}                  & \textbf{10.0}                  & \textbf{5.2}                   & \textbf{11.7}                  \\
        Abs. Improvement           &               &             & \textcolor{red!85!black}{+3.8} & \textcolor{red!85!black}{+1.9} & \textcolor{red!85!black}{+1.0} & \textcolor{red!85!black}{+2.6} \\
        \bottomrule
    \end{tabular}
    \caption{Comparison with state-of-the-art methods on Ego4D-NLQ. Notation follows \Cref{tab:sota_main}.}
    \label{tab:comparison_with_sota_ego4d_nlq}
\end{table}

\begin{table}[t]
    \fontsize{8}{9.5}\selectfont
    \setlength{\tabcolsep}{3.04pt}
    \begin{tabular}{@{}l ccc ccc@{}}
        \toprule
        \multirow{2}{*}[-0.5ex]{\textbf{Strategy}} & \multicolumn{3}{c}{\textbf{Charades-STA}} & \multicolumn{3}{c}{\textbf{ActivityNet}}                                                                     \\
        \cmidrule(lr){2-4}\cmidrule(l){5-7}
                                                   & \textbf{R1@0.3}                           & \textbf{R1@0.5}                          & \textbf{mIoU} & \textbf{R1@0.3} & \textbf{R1@0.5} & \textbf{mIoU} \\
        \midrule
        Greedy decoding                            & 83.8                                      & 71.3                                     & 61.8          & 59.1            & 42.4            & 43.8          \\
        Beam search                                & 82.7                                      & 70.0                                     & 61.1          & 59.0            & 41.9            & 44.7          \\
        Best-of-N                                  & 82.8                                      & 68.3                                     & 58.8          & 59.6            & 42.8            & 44.7          \\
        Self-consistency                           & 83.4                                      & 70.4                                     & 59.4          & 59.9            & 42.6            & 44.1          \\
        NuMD (Ours)                                & \textbf{85.5}                             & \textbf{74.5}                            & \textbf{63.7} & \textbf{68.2}   & \textbf{49.6}   & \textbf{49.2} \\
        \bottomrule
    \end{tabular}
    \caption{Comparison of decoding strategies on Charades-STA and ActivityNet Captions. All sampling-based strategies use the same $n=32$ paths as NuMD.}
    \label{tab:decoding_strategies}
\end{table}

\subsection{Comparison with Decoding Strategies}

Multi-sample aggregation is not unique to NuMD, so we compare it against representative decoding strategies on the same Qwen3.5-4B backbone. Beam search keeps the eight highest-scoring sequences, best-of-N returns the most likely of the same $n=32$ constrained paths, and self-consistency takes a majority vote over one-second bins. All sampling-based strategies share the paths, temperature, and parsing rules of NuMD, so the comparison isolates the aggregation principle, and \Cref{tab:decoding_strategies} shows that NuMD outperforms every alternative on both benchmarks.

Beam search and best-of-N optimize sequence likelihood, so they inherit the mode-seeking bias that \Cref{prop:suboptimality} identifies, and neither improves on greedy by more than 1\% on mIoU. Self-consistency aggregates the same samples as NuMD, yet discretizing them discards the overlap geometry that $\hat{J}_n$ exploits, trailing NuMD by up to 5.1\% on mIoU. The advantage therefore comes from the aggregation objective rather than from access to multiple samples.

\subsection{Ablation Study}

\Cref{tab:ablation} ablates the decisions active at the default temperature on ActivityNet Captions, where the weights are uniform by construction. Sequence-likelihood weighting reintroduces the mode-seeking bias described by \Cref{prop:suboptimality} and costs 2.5\% on mIoU. The greedy anchor contributes little on average, 0.9\%, in line with its defensive role of bounding degradation. Sampling from the full vocabulary instead of $\mathcal{S}$ loses 1.7\% even though only 1.2\% of the unconstrained paths fail to parse, so the benefit of the constraint comes from concentrating samples on numerical hypotheses rather than from preventing parse failures.

\begin{table}[t]
    \fontsize{8}{9.5}\selectfont
    \setlength{\tabcolsep}{2.45pt}
    \begin{tabular}{@{}l ccccc@{}}
        \toprule
        \textbf{Variant}                 & \textbf{R1@0.3} & \textbf{R1@0.5} & \textbf{R1@0.7} & \textbf{mIoU} & $\Delta$ \\
        \midrule
        NuMD (full)                      & \textbf{68.2}   & \textbf{49.6}   & \textbf{31.1}   & \textbf{49.2} & --       \\
        \midrule
        uniform $\to$ likelihood weights & 63.4            & 45.6            & 28.9            & 46.7          & $-$2.5   \\
        w/o greedy anchor                & 67.2            & 49.1            & 30.2            & 48.3          & $-$0.9   \\
        w/o token constraint             & 65.8            & 47.5            & 29.7            & 47.5          & $-$1.7   \\
        \midrule
        grid $\to$ candidate select      & 66.5            & 48.3            & 30.2            & 47.2          & $-$2.0   \\
        grid $\to$ weighted average      & 63.9            & 45.4            & 26.9            & 44.9          & $-$4.3   \\
        \bottomrule
    \end{tabular}
    \caption{Ablation study on ActivityNet Captions. The upper block alters the path weighting and the sample set, and the lower block replaces the aggregation rule.}
    \label{tab:ablation}
\end{table}

In the lower block, restricting \Cref{eq:aggregation} to the sampled candidates loses 2.0\% on mIoU, while averaging the endpoints costs 4.3\% and drops R1@0.7 to 26.9, below the greedy baseline of 27.4, because the linear combination drags predictions into the gaps between modes. In both cases the loss grows with distance from the expected-utility objective.

\subsection{Analysis}

\paragraph{Validity of the numerical restriction.}
Averaged over all queries, 97.3\% of the probability mass falls on $\mathcal{S}$ at timestamp positions (\Cref{tab:coverage}), with Ego4D-NLQ the lowest at 91.9\%; yet there NuMD delivers its largest relative gain (\Cref{tab:comparison_with_sota_ego4d_nlq}), and lifting the token constraint loses accuracy (\Cref{tab:ablation}), so the concentration assumed in our theory holds broadly.

\begin{table}[t]
    \centering
    \fontsize{8}{9.5}\selectfont
    \setlength{\tabcolsep}{15.02pt}
    \begin{tabular}{@{}l cc@{}}
        \toprule
        \textbf{Dataset}     & \textbf{Mass on $\mathcal{S}$ (\%)} & \textbf{Steps $<$ 95\% (\%)} \\
        \midrule
        Charades-STA         & 96.5                                & 4.5                          \\
        ActivityNet Captions & 98.8                                & 3.7                          \\
        TACoS                & 97.1                                & 3.2                          \\
        QVHighlights         & 97.5                                & 4.6                          \\
        Ego4D-NLQ            & 91.9                                & 12.9                         \\
        \midrule
        All                  & 97.3                                & 5.0                          \\
        \bottomrule
    \end{tabular}
    \caption{Validity of the numerical token constraint. ``Mass on $\mathcal{S}$'' is the average probability mass assigned to the numerical subset at timestamp positions, and ``Steps $<$ 95\%'' is the fraction of decoding steps where this mass falls below 95\%.}
    \label{tab:coverage}
\end{table}

\begin{figure}[t]
    \centering
    \includegraphics[width=\columnwidth]{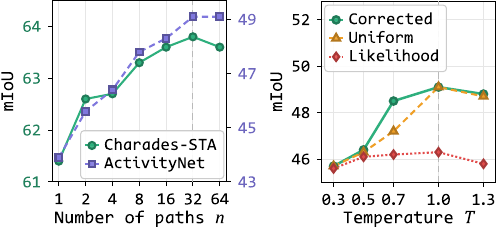}
    \caption{Analysis of NuMD on 1{,}000-query subsets. \textbf{Left}: mIoU vs.\ number of sampled paths $n$. \textbf{Right}: ActivityNet mIoU vs.\ temperature $T$ under three weighting schemes. Dashed lines mark the defaults.}
    \label{fig:analysis}
\end{figure}

\paragraph{Effect of the number of paths.}
As $n$ grows from 1 to 64 (\Cref{fig:analysis}, left), the advantage over greedy emerges within a handful of paths, consistent with the $O_p(W/\sqrt{n})$ convergence rate of the estimator, continues to rise up to $n=32$, and then flattens, with doubling from $n=32$ to $n=64$ changing mIoU by no more than 0.2 on either benchmark, so we keep $n=32$ as the default.

\paragraph{Temperature sensitivity.}
The right panel of \Cref{fig:analysis} varies $T$ from 0.3 to 1.3 on ActivityNet Captions (Charades-STA varies by less than 1\% and is omitted). Accuracy peaks at $T=1.0$ (49.1 mIoU) and dips only mildly beyond, since the importance weights of \Cref{eq:is_weight} keep the estimator aimed at the native distribution. Likelihood reranking stays near 46 mIoU throughout, so the gains come from recovering the distribution rather than selecting by likelihood. The uniform and corrected estimators coincide at $T=1$ by construction and diverge by at most 1.3\% ($T=0.7$), so the correction adds robustness while being inert at the default.

\begin{table}[t]
    \centering
    \fontsize{8}{9.5}\selectfont
    \setlength{\tabcolsep}{3.32pt}
    \begin{tabular}{@{}l ccc ccc@{}}
        \toprule
        \multirow{2}{*}[-0.5ex]{\textbf{Metric}} & \multicolumn{3}{c}{\textbf{Charades-STA}} & \multicolumn{3}{c}{\textbf{ActivityNet}}                                                          \\
        \cmidrule(lr){2-4}\cmidrule(l){5-7}
                                                 & \textbf{Greedy}                           & \textbf{+NuMD}                           & $\Delta$ & \textbf{Greedy} & \textbf{+NuMD} & $\Delta$ \\
        \midrule
        Time per sample (s)                      & 3.7                                       & 5.0                                      & +1.3     & 5.7             & 8.1            & +2.4     \\
        Peak memory (GB)                         & 21.9                                      & 23.5                                     & +1.6     & 22.8            & 24.0           & +1.2     \\
        \bottomrule
    \end{tabular}
    \caption{Inference cost of NuMD on the full evaluation sets.}
    \label{tab:cost}
\end{table}

\paragraph{Inference cost.}
\Cref{tab:cost} reports the cost measured on a single NVIDIA RTX 4090 (24 GB) GPU, a realistic deployment setting. The overhead is 35--42\% of the baseline per-sample time, and peak GPU memory grows by under 2 GB.

\section{Conclusion}

This work shows that greedy decoding is a structural source of suboptimality in MLLM-based video temporal grounding, since it maximizes token-level likelihood while the task rewards graded interval overlap. Numerical Marginal Decoding recovers this discarded information and consistently improves localization accuracy across five benchmarks without any model modification. More broadly, when a language model regresses continuous quantities, matching the decoding rule to the geometry of the evaluation metric rather than to the token likelihood may offer similar benefits, a mismatch we expect to arise well beyond temporal grounding.

\section*{Acknowledgments}
This work is supported by the National Natural Science Foundation of China (621762673083, 621760316031), the Fundamental Research Funds for the Central Universities (2023CDJYGRHZD05), the Japan Science and Technology Agency (JST) and the Agency for Science, Technology and Research (A*STAR) under the Japan-Singapore Joint Call (No. R24I6IR133), the China Scholarship Council, the Chongqing Postdoctoral Research Special Funding Project (2025CQBSHTB3161), and the China Postdoctoral Science Foundation (2026MD804682).

\bibliography{reference}

\clearpage
\setcounter{section}{0}
\setcounter{equation}{0}
\setcounter{figure}{0}
\setcounter{table}{0}
\setcounter{remark}{0}
\renewcommand{\thesection}{\Alph{section}}
\renewcommand{\theequation}{S\arabic{equation}}
\renewcommand{\thefigure}{S\arabic{figure}}
\renewcommand{\thetable}{S\arabic{table}}
\renewcommand{\thelemma}{S\arabic{lemma}}
\renewcommand{\theremark}{S\arabic{remark}}

\twocolumn[{%
    \centering
    {\LARGE\bfseries Supplementary Material for\\Numerical Marginal Decoding for Video Temporal Grounding\par}
    \vspace{2em}
}]

\noindent This supplementary material completes the argument of the main paper and documents what the page limit excluded. \Cref{sec:supp_theory} gives full proofs of Proposition 1 and Theorem 1, together with the lemmas and remarks that connect the theoretical statements to the implemented algorithm, and \Cref{sec:supp_impl} records the complete pseudocode, the numerical token subset, the prompt, all hyperparameters, and the inference cost. \Cref{sec:supp_reliability} carries the experimental evidence we consider most important beyond the main results, showing that the reported gains transfer across backbone scales and families with a single untuned configuration. \Cref{sec:supp_results} then provides the full numerical results behind the figures and ablations of the main text, \Cref{sec:supp_additional} adds sensitivity studies for the truncation constant and the grid resolution along with the measured effective sample size, \Cref{sec:supp_cases} presents qualitative case studies that visualize the implicit temporal distribution and the expected-utility surface on individual queries, and \Cref{sec:supp_datasets} closes the material with dataset statistics and the evaluation protocol.

\section{Theoretical Analysis and Proofs}
\label{sec:supp_theory}

This section provides complete proofs of Proposition 1 and Theorem 1 of the main paper, together with the supporting lemmas and several remarks that connect the theoretical statements to the implemented algorithm. Throughout, $\Omega = [0,D]^2$ for a fixed $D > 0$, and $U\colon \Omega \times \Omega \to [0,1]$ denotes the evaluation function of the main text.

\subsection{Setup and Standing Assumptions}
\label{sec:supp_setup}

We first record the notation of the main paper. The model defines conditional distributions $p_\theta(x_t \mid \mathbf{x}_{<t}, V, Q)$ over the vocabulary $\mathcal{V}$, and $\mathcal{S} \subset \mathcal{V}$ is the finite subset of valid numerical tokens. Let $\mathcal{X}_{\mathcal{S}}$ denote the set of token sequences over $\mathcal{S}$ that are completed under the sampling procedure's termination rule (a path ends when the unconstrained argmax exits $\mathcal{S}$, or at the length cap; \Cref{sec:supp_tokens}) and that parse into valid timestamp pairs, and let $f\colon \mathcal{X}_{\mathcal{S}} \to \Omega$ be the parsing function. Termination is a deterministic function of the prefix, so the set of completed sequences is prefix-free and the per-step products below define a probability distribution over it. The restricted native distribution over sequences is
\begin{equation}
    p_1(\mathbf{x})
    = \prod_{t=1}^{L}
    \frac{p_\theta(x_t \mid \mathbf{x}_{<t}, V, Q)
        \cdot \mathbf{1}[x_t \in \mathcal{S}]}
    {\sum_{v \in \mathcal{S}} p_\theta(v \mid \mathbf{x}_{<t}, V, Q)},
    \label{eq:supp_p1}
\end{equation}
and $p_1^{\mathcal{S}}(s,e) = \sum_{\mathbf{x} \colon f(\mathbf{x}) = (s,e)} p_1(\mathbf{x})$ is the induced interval distribution, matching \Cref{eq:p1s_def} of the main paper. The tempered proposal over tokens is
\begin{equation}
    q_T(v \mid \mathbf{x}_{<t})
    = \frac{\exp(z_v^t / T)}{\sum_{u \in \mathcal{S}} \exp(z_u^t / T)},
    \qquad v \in \mathcal{S},
    \label{eq:supp_qT}
\end{equation}
and $q_T^{\mathcal{S}}(s,e) = \sum_{\mathbf{x} \colon f(\mathbf{x}) = (s,e)} \prod_t q_T(x_t \mid \mathbf{x}_{<t})$ is the induced interval proposal.

Two conventions connect these definitions to the implementation. First, completed sequences that fail to parse are excluded from $\mathcal{X}_{\mathcal{S}}$ and dropped by the algorithm, so $p_1$ and $q_T$ are understood throughout as the completed-path laws conditioned on parseability. The two conditioning constants are unknown, but the estimator of \Cref{eq:is_estimator} of the main paper is self-normalized and therefore invariant to them: the per-step ratios accumulated by the algorithm equal the conditional ratios up to a constant factor common to all paths, which cancels in the self-normalized weights. Second, the first position of the numerical suffix is restricted to the digit-only subset $\mathcal{S}_0 \subset \mathcal{S}$ (\Cref{sec:supp_tokens}); we impose this restriction on $p_1$ and $q_T$ alike, renormalizing both over $\mathcal{S}_0$ at that position and suppressing it in the notation. Applying the restriction to target and proposal symmetrically preserves the support condition below, and any residual normalization mismatch at that step is again a per-query constant absorbed by self-normalization.

We next record the bounded-length assumption stated in Theorem 1 and enforced by the algorithm. Decoded numerical suffixes have length at most $K_{\max}$ for a fixed finite $K_{\max}$, since the sampling procedure enforces a length cap (at most 24 tokens in our setting); the main paper writes $K$ for the length of the individual suffix being reweighted in its \Cref{eq:is_weight}, whereas $K_{\max}$ here is the uniform bound over paths. Because $\mathcal{S}$ is finite and lengths are bounded, $\mathcal{X}_{\mathcal{S}}$ is a finite set, and consequently the supports of $p_1^{\mathcal{S}}$ and $q_T^{\mathcal{S}}$ are finite subsets of $\Omega$. Moreover, for any $T > 0$ the softmax in \Cref{eq:supp_qT} assigns positive probability to every allowed token at every step (every token of $\mathcal{S}$, and every token of $\mathcal{S}_0$ at the first position), so $q_T^{\mathcal{S}}$ is positive on all of $f(\mathcal{X}_{\mathcal{S}})$ and the support condition $\mathrm{supp}(p_1^{\mathcal{S}}) \subseteq \mathrm{supp}(q_T^{\mathcal{S}})$ of Theorem 1 holds. Finiteness of the support also yields the weight bound used in the main text,
\begin{equation}
    W := \max_{(s,e) \in \mathrm{supp}(p_1^{\mathcal{S}})}
    \frac{p_1^{\mathcal{S}}(s,e)}{q_T^{\mathcal{S}}(s,e)} < \infty .
    \label{eq:supp_W}
\end{equation}

\paragraph{Non-degenerate pairs.}
Write $\Omega_{<} := \{(s,e) \in \Omega \colon s < e\}$ for the intervals of positive length, a nonempty open subset of $\Omega$. The main text instantiates $U$ by IoU on intervals of positive length, with degenerate pairs receiving zero credit; we make that reading precise here, because under this convention $U(\mathbf{a},\mathbf{a}) = 0$ for degenerate $\mathbf{a}$ (\Cref{rem:iou}), so IoU does not satisfy condition (a) of Proposition 1 on the degenerate diagonal of $\Omega$. Throughout this section, condition (a) is therefore read as the pair of requirements (a1) $U(\mathbf{a},\mathbf{a}) = 1$ for every $\mathbf{a} \in \Omega_{<}$, and (a2) $U(\mathbf{a},\mathbf{b}) < 1$ whenever $\mathbf{a} \neq \mathbf{b}$; the distributions constructed below are supported on $\Omega_{<}$, and in part (ii) of the proposition $\mathbf{m} \in \Omega_{<}$. Both requirements hold for IoU: (a1) because an interval of positive length has unit overlap with itself, and (a2) because the intersection of two distinct intervals of positive length is strictly smaller than their union, while any pair involving a degenerate argument receives zero credit. We keep $\Omega$ closed, so that $J$, which remains continuous on all of $\Omega$, still attains its maximum there.

The following elementary consequence of the continuity assumption is used repeatedly.

\begin{lemma}[Near-diagonal credit]
    \label{lem:diagonal}
    Let $U$ be continuous in its first argument and satisfy condition (a) of Proposition 1. Then for every $\mathbf{y} \in \Omega_{<}$ and every $\eta > 0$ there exists $r > 0$ such that $U(\mathbf{x}, \mathbf{y}) \geq 1 - \eta$ for all $\mathbf{x} \in \Omega$ with $\|\mathbf{x} - \mathbf{y}\| < r$.
\end{lemma}

\begin{proof}
    The map $\mathbf{x} \mapsto U(\mathbf{x}, \mathbf{y})$ is continuous and equals $1$ at $\mathbf{x} = \mathbf{y}$ by condition (a1). The claim is the definition of continuity at $\mathbf{y}$.
\end{proof}

\Cref{lem:diagonal} shows in particular that condition (b) of Proposition 1 is implied by condition (a) together with continuity in the first argument, since $\Omega_{<}$ is open and nonempty, so every ball around a point of $\Omega_{<}$ contains other points of $\Omega_{<}$. We keep condition (b) explicit in the statement because it isolates the graded-credit property that separates temporal grounding from exact-match evaluation, where both (b) and the continuity fail.

\subsection{Proof of Proposition 1}
\label{sec:supp_prop}

We restate the proposition for convenience.

\begin{propositionA}
    Let $\Omega = [0, D]^2$ for some $D > 0$, and let $U\colon \Omega \times \Omega \to [0,1]$ be continuous in its first argument, satisfying (a) $U(\mathbf{a},\mathbf{b}) = 1$ iff $\mathbf{a}=\mathbf{b}$, and (b) $U(\mathbf{a},\mathbf{b}) > 0$ for some $\mathbf{a} \neq \mathbf{b}$. Define $J(s,e) = \mathbb{E}_{(s',e') \sim p}[U((s,e),(s',e'))]$ and $(s^*,e^*) = \arg\max_{(s,e) \in \Omega} J(s,e)$. Then (i) for any $U$ satisfying (a) and (b), there exists a distribution $p$ on $\Omega$ with unique mode $\mathbf{m}$ such that $(s^*,e^*) \neq \mathbf{m}$, and (ii) if $p$ is a point mass at $\mathbf{m}$, then $(s^*,e^*) = \mathbf{m}$ for every $U$ satisfying (a).
\end{propositionA}

The divergence between MAP and Bayes-optimal decisions under graded loss is classical in decision theory~\cite{degroot2004optimal, berger2013statistical}, and the constructions below instantiate it under the stated conditions. Throughout the proof, $p$ ranges over finitely supported distributions whose atoms lie in $\Omega_{<}$, for which the unique mode is the atom with the strictly largest mass. Since $U$ is continuous in its first argument and $p$ is a finite mixture, $J$ is continuous on the compact set $\Omega$, so a maximizer exists. The statement $(s^*,e^*) \neq \mathbf{m}$ is established by exhibiting a point $\mathbf{x}$ with $J(\mathbf{x}) > J(\mathbf{m})$, which shows that no maximizer coincides with the mode.

\begin{proof}[Proof of part (ii)]
    If $p = \delta_{\mathbf{m}}$ with $\mathbf{m} \in \Omega_{<}$, then $J(\mathbf{x}) = U(\mathbf{x}, \mathbf{m})$. By condition (a1), $J(\mathbf{m}) = 1$, and by condition (a2), $J(\mathbf{x}) < 1$ for every $\mathbf{x} \neq \mathbf{m}$, so $\mathbf{m}$ is the unique maximizer.
\end{proof}

\begin{proof}[Proof of part (i)]
    We distinguish two cases according to whether $U$ is symmetric on $\Omega_{<}$.

    \emph{Case 1: there exist $\mathbf{x} \neq \mathbf{y}$ in $\Omega_{<}$ with $U(\mathbf{x},\mathbf{y}) \neq U(\mathbf{y},\mathbf{x})$.}
    Without loss of generality assume $u := U(\mathbf{x},\mathbf{y}) > U(\mathbf{y},\mathbf{x}) =: u'$. Note $u < 1$ by condition (a2). Define
    \[
        p \;=\; \mu\,\delta_{\mathbf{y}} + (1-\mu)\,\delta_{\mathbf{x}},
        \qquad \mu \in \left(\tfrac{1}{2},\; \mu_0\right),
    \]
    with $\mu_0 := (1-u')/(2-u-u')$. The interval is nonempty because $u > u'$ gives $\mu_0 > \tfrac{1}{2}$, and $u \leq 1$ gives $\mu_0 \leq 1$. Since $\mu > \tfrac{1}{2}$, the unique mode is $\mathbf{m} = \mathbf{y}$. Direct computation yields
    \[
        J(\mathbf{x}) - J(\mathbf{y})
        = \mu\,(u - 1) + (1-\mu)\,(1 - u'),
    \]
    which is positive precisely when $\mu < \mu_0$. Hence $J(\mathbf{x}) > J(\mathbf{m})$ and the mode is not a maximizer.

    \emph{Case 2: $U$ is symmetric on $\Omega_{<}$, $U(\mathbf{x},\mathbf{y}) = U(\mathbf{y},\mathbf{x})$ for all $\mathbf{x}, \mathbf{y} \in \Omega_{<}$.}
    Fix any two distinct points $\mathbf{u}, \mathbf{v} \in \Omega_{<}$ and set $c := U(\mathbf{u},\mathbf{v}) \in [0,1)$, where $c < 1$ by condition (a2). Let $\eta := (1-c)/8 > 0$. By \Cref{lem:diagonal} applied at $\mathbf{u}$, and by continuity of $U(\cdot\,,\mathbf{v})$ at $\mathbf{u}$, there exists $\mathbf{y} \in \Omega_{<}$, which is possible because $\Omega_{<}$ is open, with $0 < \|\mathbf{y}-\mathbf{u}\| < \|\mathbf{u}-\mathbf{v}\|$ such that
    \[
        U(\mathbf{y},\mathbf{u}) \geq 1-\eta
        \qquad\text{and}\qquad
        |U(\mathbf{y},\mathbf{v}) - c| \leq \eta .
    \]
    In particular $\mathbf{y} \notin \{\mathbf{u},\mathbf{v}\}$. Define
    \[
        p \;=\; \mu\,\delta_{\mathbf{v}} + \nu\,\delta_{\mathbf{u}} + \nu\,\delta_{\mathbf{y}},
        \qquad \mu = \tfrac{3}{2}\nu,
        \quad \nu = \tfrac{2}{7},
    \]
    so that $\mu + 2\nu = 1$ and, since $\mu > \nu$, the unique mode is $\mathbf{m} = \mathbf{v}$. Using symmetry to orient every evaluation of $U$ so that its first argument is the one controlled by continuity,
    \begin{align}
        J(\mathbf{v}) & = \mu + \nu\,U(\mathbf{u},\mathbf{v}) + \nu\,U(\mathbf{y},\mathbf{v})
        \;\leq\; \mu + \nu\,(2c + \eta), \label{eq:supp_Jv}                                   \\
        J(\mathbf{u}) & = \mu\,U(\mathbf{u},\mathbf{v}) + \nu + \nu\,U(\mathbf{y},\mathbf{u})
        \;\geq\; \mu c + \nu\,(2 - \eta). \label{eq:supp_Ju}
    \end{align}
    Subtracting \Cref{eq:supp_Jv} from \Cref{eq:supp_Ju},
    \begin{align*}
        J(\mathbf{u}) - J(\mathbf{v})
         & \;\geq\; \nu\,(2 - 2c - 2\eta) - \mu\,(1-c)     \\
         & \;=\; \nu\left[\tfrac{1}{2}(1-c) - 2\eta\right]
        \;=\; \nu\,\frac{1-c}{4} \;>\; 0,
    \end{align*}
    where the middle equality uses $\mu = \tfrac{3}{2}\nu$ and the last uses $\eta = (1-c)/8$. Hence $J(\mathbf{u}) > J(\mathbf{m})$ and the mode is not a maximizer.

    In both cases we have produced a distribution with a unique mode that no maximizer of $J$ equals, which proves part (i).
\end{proof}

The construction in Case 2 formalizes the two-interval picture of the main text. The region containing the mode holds the single most probable element, while the competing region carries more total mass split between nearby elements, mirroring how the probability of an interval is split across surface spellings under the many-to-one parsing map. The mode collects at most graded credit from the competing region, whereas a prediction inside that region collects nearly full credit from both of its elements.

We close this part with two instantiations.

\emph{A slowly decaying utility.} Let $U(\mathbf{a},\mathbf{b}) = \exp(-\|\mathbf{a}-\mathbf{b}\|^2/\sigma^2)$, which satisfies all conditions of the proposition. Place mass $0.51$ at $\mathbf{m}_A$ and $0.49$ at $\mathbf{m}_B$ with $\|\mathbf{m}_A - \mathbf{m}_B\| = d$ chosen so that $\rho := e^{-d^2/(4\sigma^2)} = 0.75$. The midpoint $\mathbf{x}$ of the two atoms satisfies $J(\mathbf{x}) = \rho = 0.75$, while the mode satisfies $J(\mathbf{m}_A) = 0.51 + 0.49\,\rho^4 \approx 0.665$. The intermediate prediction strictly beats the mode, which is the mechanism described in the main text for utilities whose decay is slow relative to the separation of the two regions.

\emph{The IoU utility.} For IoU the credit between disjoint intervals is zero, and the operative mechanism is mass splitting. Take $D = 10$ and atoms $[0,4]$ with mass $0.4$ and $[5,9]$, $[5.2,9.2]$ with mass $0.3$ each. The unique mode is $[0,4]$ with $J([0,4]) = 0.4$, while $J([5,9]) = 0.3 + 0.3 \cdot \mathrm{IoU}([5,9],[5.2,9.2]) = 0.3 + 0.3 \cdot \tfrac{3.8}{4.2} \approx 0.571$. The mode is far from optimal precisely because the competing mass is split between two near-identical intervals, mirroring the split of interval probability across surface spellings.

\subsection{Proof of Theorem 1}
\label{sec:supp_thm}

We restate the theorem.

\begin{theoremA}
    Let $\Omega = [0,D]^2$, let $\mathcal{S}$ be finite, and let decoded numerical suffixes have bounded length. Let $\{(s_i,e_i)\}_{i=1}^n \overset{\mathrm{i.i.d.}}{\sim} q_T^{\mathcal{S}}$ with $\mathrm{supp}(p_1^{\mathcal{S}}) \subseteq \mathrm{supp}(q_T^{\mathcal{S}})$, and let $w_i = p_1^{\mathcal{S}}(s_i,e_i)/q_T^{\mathcal{S}}(s_i,e_i)$. Let $U$ be Lipschitz continuous in its first argument on $\Omega$, and let $\hat{J}_n$ be the self-normalized estimator of \Cref{eq:is_estimator} of the main paper, with $J(s,e) = \mathbb{E}_{(s',e') \sim p_1^{\mathcal{S}}}[U((s,e),(s',e'))]$. Then (i) $\hat{J}_n \to J$ uniformly on $\Omega$ almost surely as $n \to \infty$, and (ii) if $J$ has a unique maximizer $(s^*,e^*)$, then $\arg\max \hat{J}_n \to (s^*,e^*)$ almost surely.
\end{theoremA}

At finite $n$ the maximizer of $\hat{J}_n$ need not be unique, so $\arg\max \hat{J}_n$ in part (ii) is to be read as any selection from that set; the proof below establishes the statement in the stronger form that every maximizer converges to $(s^*,e^*)$.

Write $\mathbf{X}_i := (s_i, e_i)$, $q := q_T^{\mathcal{S}}$, and $p := p_1^{\mathcal{S}}$. As recorded in \Cref{sec:supp_setup}, the support $\mathcal{Y} := \mathrm{supp}(q) = \{\mathbf{y}_1, \dots, \mathbf{y}_M\}$ is a finite subset of $\Omega$, and $w(\mathbf{y}) := p(\mathbf{y})/q(\mathbf{y}) \leq W$ on $\mathcal{Y}$. The self-normalized form of $\hat{J}_n$ is the standard weighted-average estimator of importance sampling~\cite{hesterberg1995weighted}, and the following identities are its basis.

\begin{lemma}[Unbiasedness identities]
    \label{lem:identities}
    Under the support condition, $\mathbb{E}_{q}[w(\mathbf{X})] = 1$ and $\mathbb{E}_{q}[w(\mathbf{X})\,U(\mathbf{x}, \mathbf{X})] = J(\mathbf{x})$ for every $\mathbf{x} \in \Omega$.
\end{lemma}

\begin{proof}
    Both are direct computations over the finite support,
    \[
        \mathbb{E}_{q}[w(\mathbf{X})]
        = \sum_{\mathbf{y} \in \mathcal{Y}} q(\mathbf{y})\,\frac{p(\mathbf{y})}{q(\mathbf{y})}
        = \sum_{\mathbf{y} \in \mathcal{Y}} p(\mathbf{y}) = 1,
    \]
    where the last equality uses $\mathrm{supp}(p) \subseteq \mathcal{Y}$, and identically $\mathbb{E}_{q}[w(\mathbf{X})\,U(\mathbf{x},\mathbf{X})] = \sum_{\mathbf{y}} p(\mathbf{y})\,U(\mathbf{x},\mathbf{y}) = J(\mathbf{x})$.
\end{proof}

\begin{proof}[Proof of part (i)]
    Let $N_n(\mathbf{y}) := |\{i \leq n \colon \mathbf{X}_i = \mathbf{y}\}|$ count the samples landing on each support point. Grouping equal samples, the estimator becomes
    \begin{equation}
        \hat{J}_n(\mathbf{x})
        = \sum_{\mathbf{y} \in \mathcal{Y}} \hat{\pi}_n(\mathbf{y})\,U(\mathbf{x},\mathbf{y}),
        \label{eq:supp_pihat}
    \end{equation}
    where $\hat{\pi}_n(\mathbf{y}) := N_n(\mathbf{y})\,w(\mathbf{y}) \,/ \sum_{\mathbf{y}'} N_n(\mathbf{y}')\,w(\mathbf{y}')$, with the convention $\hat{J}_n := 0$ if the denominator vanishes; in our instantiation every weight is strictly positive since softmax probabilities are, and in any case the denominator is eventually positive on the almost-sure event below, so the convention does not affect the limit.
    By the strong law of large numbers, $N_n(\mathbf{y})/n \to q(\mathbf{y})$ almost surely for each of the finitely many $\mathbf{y} \in \mathcal{Y}$, and the intersection of these events has probability one. On this event, the numerator of $\hat{\pi}_n(\mathbf{y})$ divided by $n$ converges to $q(\mathbf{y})\,w(\mathbf{y}) = p(\mathbf{y})$, and the denominator divided by $n$ converges to $\sum_{\mathbf{y}'} p(\mathbf{y}') = 1$ by \Cref{lem:identities}, so that $\hat{\pi}_n(\mathbf{y}) \to p(\mathbf{y})$ for every $\mathbf{y} \in \mathcal{Y}$. Since $0 \leq U \leq 1$,
    \begin{align*}
        \sup_{\mathbf{x} \in \Omega} \big|\hat{J}_n(\mathbf{x}) - J(\mathbf{x})\big|
         & = \sup_{\mathbf{x} \in \Omega} \Big|\sum_{\mathbf{y} \in \mathcal{Y}} \big(\hat{\pi}_n(\mathbf{y}) - p(\mathbf{y})\big)\, U(\mathbf{x},\mathbf{y})\Big| \\
         & \leq \sum_{\mathbf{y} \in \mathcal{Y}} \big|\hat{\pi}_n(\mathbf{y}) - p(\mathbf{y})\big|
        \;\longrightarrow\; 0
    \end{align*}
    almost surely, which is the claimed uniform convergence.
\end{proof}

\begin{proof}[Proof of part (ii)]
    The argument is the standard consistency argument for maximizers of uniformly convergent criteria~\cite{vaart1998asymptotic}. Lipschitz continuity of $U$ in its first argument makes $J(\mathbf{x}) = \sum_{\mathbf{y}} p(\mathbf{y})\, U(\mathbf{x},\mathbf{y})$ and every $\hat{J}_n$ Lipschitz on $\Omega$, so maximizers exist by compactness. Let $\mathbf{x}^* := (s^*,e^*)$ be the unique maximizer of $J$ and let $\hat{\mathbf{x}}_n$ be any maximizer of $\hat{J}_n$. Fix $\varepsilon > 0$ and let $K_\varepsilon := \{\mathbf{x} \in \Omega \colon \|\mathbf{x} - \mathbf{x}^*\| \geq \varepsilon\}$. If $K_\varepsilon$ is empty there is nothing to prove. Otherwise $K_\varepsilon$ is compact, so $\gamma := J(\mathbf{x}^*) - \max_{K_\varepsilon} J > 0$ by uniqueness of the maximizer. On the almost-sure event of part (i), there is $n_0$ with $\sup_\Omega |\hat{J}_n - J| < \gamma/2$ for all $n \geq n_0$. For such $n$ and any $\mathbf{z} \in K_\varepsilon$,
    \[
        \hat{J}_n(\mathbf{z})
        \leq J(\mathbf{z}) + \tfrac{\gamma}{2}
        \leq J(\mathbf{x}^*) - \tfrac{\gamma}{2}
        < \hat{J}_n(\mathbf{x}^*)
        \leq \hat{J}_n(\hat{\mathbf{x}}_n),
    \]
    so $\hat{\mathbf{x}}_n \notin K_\varepsilon$, that is $\|\hat{\mathbf{x}}_n - \mathbf{x}^*\| < \varepsilon$ for all $n \geq n_0$. Since $\varepsilon$ was arbitrary, $\hat{\mathbf{x}}_n \to \mathbf{x}^*$ almost surely.
\end{proof}

Continuity of $U$ in its first argument would suffice for both parts of the theorem; Lipschitz continuity is assumed because the rate discussion below and the grid-resolution bound of \Cref{rem:grid} rely on it.

\subsection{Convergence Rate and Effective Sample Size}
\label{sec:supp_rate}

The main text states the rate $\|\hat{J}_n - J\|_\infty = O_p(W/\sqrt{n})$. We derive the pointwise version and indicate the extension to the supremum. Fix $\mathbf{x} \in \Omega$ and set
\[
    A_n := \frac{1}{n}\sum_{i=1}^n w_i\,U(\mathbf{x}, \mathbf{X}_i),
    \qquad
    B_n := \frac{1}{n}\sum_{i=1}^n w_i,
\]
so that $\hat{J}_n(\mathbf{x}) = A_n / B_n$. Each summand of $A_n$ and $B_n$ lies in $[0, W]$, and by \Cref{lem:identities} their means are $J(\mathbf{x})$ and $1$. Hoeffding's inequality~\cite{hoeffding1963probability} gives, for any $\varepsilon > 0$,
\begin{gather*}
    \mathbb{P}\big(|A_n - J(\mathbf{x})| \geq \varepsilon\big) \leq 2 e^{-2n\varepsilon^2/W^2}, \\
    \mathbb{P}\big(|B_n - 1| \geq \varepsilon\big) \leq 2 e^{-2n\varepsilon^2/W^2}.
\end{gather*}
On the event $B_n \geq \tfrac{1}{2}$, whose complement has exponentially small probability, and using $J(\mathbf{x}) \leq 1$,
\begin{align*}
    \big|\hat{J}_n(\mathbf{x}) - J(\mathbf{x})\big|
     & = \frac{|A_n - J(\mathbf{x})\,B_n|}{B_n}      \\
     & \leq 2\,|A_n - J(\mathbf{x})| + 2\,|B_n - 1|,
\end{align*}
so $|\hat{J}_n(\mathbf{x}) - J(\mathbf{x})| = O_p(W/\sqrt{n})$ for each fixed $\mathbf{x}$. The supremum over $\Omega$ inherits the same rate with enlarged constants, either through the finite-support bound in the proof of part (i), whose constant depends on the support size $M$, or through a covering argument over $\Omega$ enabled by the Lipschitz continuity of $U$, whose constant depends on $D$ and the Lipschitz constant of $U$. This matches the rate quoted in the main text and is consistent with standard concentration results for self-normalized importance sampling~\cite{agapiou2017importance}.

In practice the binding quantity is the effective sample size~\cite{kong1992note} $n_{\mathrm{eff}} = (\sum_i w_i)^2 / \sum_i w_i^2$, which equals $n$ when all weights coincide and degrades as $q_T^{\mathcal{S}}$ departs from $p_1^{\mathcal{S}}$. At $T = 1$ all weights equal one and the estimator operates in the plain Monte Carlo regime noted in the main text.

\subsection{Connecting the Theorem to the Algorithm}
\label{sec:supp_remarks}

\begin{remark}[Sequence-level weights]
    \label{rem:seqweights}
    The implementation accumulates weights at the sequence level, assigning a sampled path $\mathbf{x}$ the weight $w(\mathbf{x}) = p_1(\mathbf{x}) / \prod_t q_T(x_t \mid \mathbf{x}_{<t})$, rather than at the interval level as stated in the theorem, and both choices are valid. Viewing the sample space as the finite path set $\mathcal{X}_{\mathcal{S}}$ and the utility as $U(\cdot\,, f(\mathbf{x}))$, the identities of \Cref{lem:identities} hold verbatim, since $\mathbb{E}[w(\mathbf{X})\,U(\mathbf{x}, f(\mathbf{X}))] = \sum_{\mathbf{y} \in \mathcal{X}_{\mathcal{S}}} p_1(\mathbf{y})\,U(\mathbf{x}, f(\mathbf{y})) = J(\mathbf{x})$ by the definition of the marginal $p_1^{\mathcal{S}}$. The proofs of both parts of the theorem then apply without change, with $W$ redefined as the maximum sequence-level ratio, which is again finite because the path set is finite.
\end{remark}

\begin{remark}[Greedy anchor]
    \label{rem:anchor}
    The algorithm appends the greedy continuation as one additional path with its own weight $w_0 \leq W$. Since $\tfrac{1}{n}\sum_{i=1}^n w_i \to 1$ almost surely, the total stochastic weight $\sum_i w_i$ diverges, so the normalized weight of the deterministic path, $w_0 / (w_0 + \sum_i w_i)$, vanishes almost surely. The perturbation it induces on $\hat{J}_n$ is bounded by this normalized weight, so both conclusions of the theorem are unaffected: the anchor keeps the greedy candidate in the aggregation at every finite $n$, while its influence on the asymptotics vanishes.
\end{remark}

\begin{remark}[Lipschitz continuity of IoU]
    \label{rem:iou}
    For a reference interval $\mathbf{y} = (s',e')$ with length $\ell = e' - s' > 0$, write $I(\mathbf{x}) = |\mathbf{x} \cap \mathbf{y}|$ and $V(\mathbf{x}) = |\mathbf{x} \cup \mathbf{y}| \geq \ell$. Both $I$ and $V$ change by at most $\|\mathbf{x} - \mathbf{x}'\|_1$ when the endpoints of $\mathbf{x}$ move, so
    \begin{multline*}
        \big|\mathrm{IoU}(\mathbf{x},\mathbf{y}) - \mathrm{IoU}(\mathbf{x}',\mathbf{y})\big| \\
        \leq \frac{|I(\mathbf{x}) - I(\mathbf{x}')| + |V(\mathbf{x}) - V(\mathbf{x}')|}{\ell}
        \leq \frac{2}{\ell}\,\|\mathbf{x} - \mathbf{x}'\|_1 .
    \end{multline*}
    Taking the maximum of $2/\ell$ over the support intervals of positive length gives a uniform Lipschitz constant on valid first arguments. The degenerate cases follow the zero convention of the main text, computed through the clamped intersection $I(\mathbf{x}) = \max(0,\, \min(e,e') - \max(s,s'))$ and length $|\mathbf{x}| = \max(0,\, e - s)$, which assign $\mathrm{IoU}(\mathbf{x},\mathbf{y}) = 0$ whenever the first argument satisfies $s \geq e$. A reference of zero length contributes the zero function, which is trivially Lipschitz, and for references of positive length the clamped $I$ and $|\mathbf{x}|$ remain $1$-Lipschitz in $\|\cdot\|_1$, so the bound above extends to all of $\Omega$ with constant at most $3/\ell$. This verifies the condition assumed in the theorem for the IoU utility.
\end{remark}

\begin{remark}[Weight truncation]
    \label{rem:truncation}
    The implementation truncates log-weights at their median plus a constant $c$ before self-normalization, adopting the truncation idea of \citet{ionides2008truncated}. Unlike the thresholds of \citet{ionides2008truncated}, which grow with $n$ and thereby preserve consistency, our threshold is fixed, so at any fixed $c$ the truncated estimator converges to a biased limit: the bias is bounded by the probability mass whose weight exceeds the threshold, is traded for a variance reduction at the moderate $n$ used in practice, and vanishes as $c \to \infty$, where the untruncated estimator analyzed above is recovered. Theorem 1 therefore applies verbatim to the untruncated weights, and we treat the fixed-$c$ variant as a variance-control device without restating the theorem for it.
\end{remark}

\begin{remark}[Cost of the numerical restriction]
    \label{rem:coverage}
    Theorem 1 estimates the expected utility under $p_1^{\mathcal{S}}$, whereas the decision problem of the main text is posed under the model's implicit temporal distribution $p_\theta$. The two differ only through the per-step restriction to $\mathcal{S}$, and the gap admits an elementary bound. Fix the shared prefix and compare the two laws over the numerical suffix, whose extent is decided by the unconstrained argmax and is therefore the same for both. At every step the restricted conditional of \Cref{eq:supp_p1} is the conditioning of $p_\theta(\cdot \mid \mathbf{x}_{<t}, V, Q)$ on the event $\{x_t \in \mathcal{S}\}$, whose total variation distance from the unrestricted conditional is exactly $1 - Z_t$ with $Z_t := \sum_{v \in \mathcal{S}} p_\theta(v \mid \mathbf{x}_{<t}, V, Q)$. Telescoping over the at most $K_{\max}$ steps of the suffix bounds the total variation distance between the two path laws by $\sum_{t \leq K_{\max}} \mathbb{E}_{p_1}[1 - Z_t]$, and since $U$ takes values in $[0,1]$,
    \begin{equation}
        \sup_{\mathbf{x} \in \Omega}
        \big| J_{p_\theta}(\mathbf{x}) - J_{p_1^{\mathcal{S}}}(\mathbf{x}) \big|
        \;\leq\; \sum_{t \leq K_{\max}} \mathbb{E}_{p_1}\!\left[1 - Z_t\right]
        \;\leq\; K_{\max}\,\bar{\varepsilon},
        \label{eq:supp_coverage}
    \end{equation}
    where $\bar{\varepsilon} := \max_t \mathbb{E}_{p_1}[1 - Z_t]$ is the average per-step mass falling outside $\mathcal{S}$. Two caveats deserve to be stated plainly. First, the bound grows linearly in the suffix length, so the per-position mass reported in the main paper, a $97.3\%$ average and $91.9\%$ on Ego4D-NLQ, does not by itself make the sequence-level gap small. Second, the bound is loose in exactly the way that matters here: it charges the entire off-$\mathcal{S}$ mass as distortion of the parsed interval, whereas much of that mass sits on tokens that \emph{end} the numeric span, such as \texttt{ seconds} or a trailing period, which the termination rule of \Cref{sec:supp_setup} already accounts for as the end of the path. Consistent with this, Ego4D-NLQ, where the per-step mass on $\mathcal{S}$ is lowest, is also where NuMD delivers its largest relative gain. We therefore treat the closeness of $p_1^{\mathcal{S}}$ to $p_\theta$ as an empirical claim, supported by the per-position mass and by the ablation in which lifting the token constraint lowers every metric (\Cref{tab:supp_ablation_tacos}), rather than as a consequence of \Cref{eq:supp_coverage}. Note finally that the per-step renormalization of \Cref{eq:supp_p1} is not the same as conditioning the sequence law on all of its tokens lying in $\mathcal{S}$; the two agree only when $\prod_t Z_t$ does not depend on the path.
\end{remark}

\begin{remark}[Grid search]
    \label{rem:grid}
    Part (ii) of Theorem 1 maximizes over $\Omega$, while \Cref{alg:supp_nmd} maximizes over a finite grid $\mathcal{G}$ inside the box $[\ell_0, D]^2$ with $\ell_0 := \max(0, \min_i s_i)$. Two elementary observations close the gap. First, restricting the search box is harmless. For any fixed $e$ and any $s < \ell_0$, every intersection $|(s,e) \cap (s_i,e_i)|$ equals $\max(0, \min(e,e_i) - s_i)$ and is therefore independent of $s$, while every union $(e-s) + (e_i - s_i) - |(s,e) \cap (s_i,e_i)|$ is strictly decreasing in $s$; hence $\hat{J}_n(s,e) \leq \hat{J}_n(\ell_0,e)$ and some maximizer of $\hat{J}_n$ over $\Omega$ lies in the box. Second, $\hat{J}_n$ is a convex combination of the maps $U(\cdot\,,(s_i,e_i))$ and is therefore Lipschitz with the constant of \Cref{rem:iou}, namely $L \leq 3/\ell_{\min}$ where $\ell_{\min}$ is the shortest sampled interval of positive length. If every point of the box lies within $\|\cdot\|_1$ distance $\delta$ of a grid point, then the grid maximizer $\hat{\mathbf{x}}_n^{\mathcal{G}}$ satisfies $\hat{J}_n(\hat{\mathbf{x}}_n^{\mathcal{G}}) \geq \max_\Omega \hat{J}_n - L\delta$, and comparing with the maximizer $\mathbf{x}^*$ of $J$ through $\|\hat{J}_n - J\|_\infty$ twice gives
    \begin{equation}
        J(\mathbf{x}^*) - J\big(\hat{\mathbf{x}}_n^{\mathcal{G}}\big)
        \;\leq\; L\,\delta \;+\; 2\,\big\|\hat{J}_n - J\big\|_\infty ,
        \label{eq:supp_grid}
    \end{equation}
    whose second term vanishes almost surely by part (i). Discretization therefore costs at most $L\delta$ in expected utility at every $n$, which is the quantitative form of the grid-resolution argument of the main text, and the dependence of $L$ on $\ell_{\min}$ is why the resolution needed is set by the shortest sampled interval rather than by the video length; \Cref{sec:supp_sensitivity} measures where this begins to bind. Samples whose parsed endpoints fall outside $\Omega$ are retained in the estimator but cannot be returned, since the decision problem is posed on $\Omega$.
\end{remark}

\section{Algorithm and Implementation Details}
\label{sec:supp_impl}

\subsection{Pseudocode}
\label{sec:supp_algo}

\Cref{alg:supp_nmd} presents the complete NuMD procedure. The three blocks correspond to the three components of the main paper, namely constrained proposal sampling, importance-weighted expected-utility estimation, and Bayes-risk minimization.

\begin{algorithm}[tb]
    \caption{Numerical Marginal Decoding}
    \label{alg:supp_nmd}
    \begin{algorithmic}[1]
        \REQUIRE video $V$, query $Q$; paths $n$, temperature $T$,
        truncation constant $c$, grid $\mathcal{G}$
        \STATE Greedily decode until the unconstrained argmax emits a digit
        token; cache the shared prefix
        \IF{the answer ends, or no digit token appears within 100 steps}
        \RETURN greedy output
        \COMMENT{engagement, \Cref{sec:supp_tau}}
        \ENDIF
        \FOR{$i = 0, 1, \dots, n$ \textbf{in parallel}}
        \REPEAT
        \STATE $x_t^{(i)} \gets$ unconstrained argmax if $i = 0$
        (the greedy anchor, \Cref{rem:anchor}), else a sample from
        $q_T(\cdot \mid \mathbf{x}_{<t}^{(i)})$
        over $\mathcal{S}$ ($\mathcal{S}_0$ at the first step)
        \STATE $\log w_i \mathrel{+}=
            \log p_1(x_t^{(i)} \mid \cdot)
            - \log q_T(x_t^{(i)} \mid \cdot)$
        \UNTIL{unconstrained argmax exits the allowed set, or length cap}
        \ENDFOR
        \STATE Parse each path into $(s_i, e_i)$; drop unparseable paths
        \IF{no path parses}
        \RETURN greedy output
        \ENDIF
        \STATE $\log w_i \gets \min\!\big(\log w_i,\;
            \operatorname{median}_j \log w_j + c\big)$ \quad for all $i$
        \STATE $\tilde{w}_i \gets w_i / \sum_j w_j$
        \RETURN $\arg\max_{(s,e) \in \mathcal{G}}
            \sum_i \tilde{w}_i\, \mathrm{IoU}\big((s,e),\,(s_i,e_i)\big)$
    \end{algorithmic}
\end{algorithm}

\subsection{Numerical Token Subset and Parsing}
\label{sec:supp_tokens}

The subset $\mathcal{S}$ is defined at the character level and instantiated per tokenizer. A token belongs to $\mathcal{S}$ when every character it decodes to lies in the allowed set, which comprises the digits 0 through 9, the decimal point, the space, the hyphen and the comma used as interval delimiters, the colon used in \texttt{mm:ss} and \texttt{hh:mm:ss} spellings, and the letters \texttt{t} and \texttt{o} so that the connector \texttt{to} between two timestamps survives. This minimal expansion admits the \texttt{X to Y} output format while other words a model might emit, such as \texttt{seconds} or \texttt{between}, still require letters outside the set and therefore end the path. The enumeration is built once per tokenizer by decoding every vocabulary entry and testing it against the allowed set, so no token list is hand-maintained. For the Qwen3.5 tokenizer this yields $|\mathcal{S}| = 264$ tokens, ten of which form the digit-only subset $\mathcal{S}_0$ eligible at the first position. The first sampled position is restricted to $\mathcal{S}_0$, a restriction imposed on the target and proposal distributions alike (\Cref{sec:supp_setup}). Surface variants such as \texttt{12.5} and \texttt{0:12.5} are distinct sequences that parse to the same temporal value, which instantiates the many-to-one structure of the implicit temporal distribution.

A path remains alive while its own unconstrained argmax stays inside $\mathcal{S}$, so the model itself decides where the numerical span ends, subject to a length cap of 24 tokens. Parsing recognizes the spellings \texttt{hh:mm:ss}, \texttt{mm:ss}, and bare decimal seconds, tried in that order so a three-part timestamp is never truncated, and converts each to seconds. The first two time tokens of a path form its interval, endpoints that arrive out of order are sorted, and paths from which no two time tokens can be parsed are dropped.

\subsection{Prompt Template}
\label{sec:supp_prompt}

All benchmarks share a single prompt, used verbatim for greedy decoding and NuMD so that the comparison isolates the decoding procedure. The video precedes the text in the multimodal message, and the model's chat template is applied with thinking disabled so that outputs keep a consistent timestamp format:

\begin{quote}
    \texttt{Give you a textual query: \{Q\}} \\
    \texttt{When does the described content occur in the video?} \\
    \texttt{Return the timestamp in seconds.}
\end{quote}

The one exception is Ego4D-NLQ, whose queries are natural-language questions rather than event descriptions, so asking for a timestamp directly often makes the model answer the question without grounding it. We therefore use a two-turn variant that first asks the model to answer the question and give an initial time range, in the format \texttt{The relevant time is X to Y seconds}, and then asks it to give the precise time range in a second turn, with the full question, answer, and initial estimate already in the conversation history. The parser prefers the trailing \texttt{X to Y seconds} pattern, so numeric content inside the answer, for example a count, does not pollute the timestamp extraction.

\subsection{Adaptive Engagement}
\label{sec:supp_tau}

NuMD marginalizes over numerical continuations, so it engages only when the model actually begins one. The first stage of \Cref{alg:supp_nmd} decodes greedily until the unconstrained argmax emits its first digit token and caches the shared prefix at that point. If the model instead ends its answer, or produces 100 tokens without any digit, the query is answered with the plain greedy output and no path is sampled. Engagement is therefore a structural property of the decoded output rather than a tuned threshold. NuMD activates exactly on the queries where a numerical prediction exists to be marginalized, and it leaves every other query untouched, so non-engagement can never change a prediction. In practice the prompt of \Cref{sec:supp_prompt} elicits a timestamp for nearly every query, and the rare non-engagements are answers that terminate without numeric content. The inference cost reported in \Cref{sec:supp_hyper} averages over engaged and skipped queries, so it reflects the behavior a deployment would observe.

\subsection{Hyperparameters and Infrastructure}
\label{sec:supp_hyper}

NuMD runs with a single configuration on all five benchmarks, without any per-dataset tuning: $n = 32$ sampled paths, temperature $T = 1.0$, and truncation constant $c = 1.0$. All experiments use Qwen3.5-4B with frozen parameters on two NVIDIA A100 80GB GPUs. Videos are sampled at 2 fps, and ActivityNet frames are additionally resized to 480p. The implementation builds on PyTorch~\cite{paszke2019pytorch} and HuggingFace Transformers~\cite{wolf2020transformers}. Paths are sampled from the shared prefix cache in memory-bounded chunks of four, so peak GPU memory stays flat as $n$ grows. The aggregation grid $\mathcal{G}$ is uniform with $200 \times 200$ points spanning from the earliest sampled start time to the video duration, and the vectorized grid search completes in under 20 ms per query.

\begin{table}[htbp]
    \centering
    \begin{adjustbox}{width=\linewidth}
        \begin{tabular}{l | c c c | c c c}
            \toprule
            \multirow{2}{*}{\textbf{Metric}} & \multicolumn{3}{c}{\textbf{Charades-STA}} & \multicolumn{3}{c}{\textbf{ActivityNet Captions}}                                                                              \\
                                             & \textbf{Baseline}                         & \textbf{+NuMD}                                    & \textbf{Overhead} & \textbf{Baseline} & \textbf{+NuMD} & \textbf{Overhead} \\
            \midrule
            Total time (hours)               & 3.8                                       & 5.2                                               & +1.4              & 27.0              & 38.3           & +11.3             \\
            Per-sample time (s)              & 3.7                                       & 5.0                                               & +1.3              & 5.7               & 8.1            & +2.4              \\
            Peak GPU memory (GB)             & 21.9                                      & 23.5                                              & +1.6              & 22.8              & 24.0           & +1.2              \\
            \bottomrule
        \end{tabular}
    \end{adjustbox}
    \caption{Cost of NuMD relative to greedy decoding on the full test sets of Charades-STA and ActivityNet Captions.}
    \label{tab:supp_cost}
\end{table}

\paragraph{Inference cost.}
Unlike the accuracy experiments above, which run on two A100 80GB GPUs, the latency and memory measurements in this section are collected on a single NVIDIA RTX 4090 (24 GB) GPU with an Intel Core i9-13900KF CPU and 64 GB of system memory, running Ubuntu Server 22.04.5 LTS, to reflect a realistic single-GPU deployment setting. \Cref{tab:supp_cost} reports the cost of NuMD relative to greedy decoding on the full evaluation sets of Charades-STA and ActivityNet Captions. The overhead is 1.3 seconds per sample on Charades-STA and 2.4 seconds on ActivityNet Captions, which correspond to 35\% and 42\% of the baseline per-sample time, so the sampled paths cost well under half of what the encoding-dominated baseline forward pass already spends. Peak GPU memory grows by under 2 GB on both datasets, since the additional paths share the video's key-value cache and diverge only in their short numerical suffixes.

\begin{table*}[htbp]
    \centering
    \begin{adjustbox}{width=0.98\textwidth}
        \begin{tabular}{l l | c c c c | c c c c}
            \toprule
            \multirow{2}{*}{\textbf{Backbone}}    & \multirow{2}{*}{\textbf{Method}} & \multicolumn{4}{c|}{\textbf{Charades-STA}} & \multicolumn{4}{c}{\textbf{QVHighlights}}                                                                                                              \\
                                                  &                                  & \textbf{R1@0.3}                            & \textbf{R1@0.5}                           & \textbf{R1@0.7} & \textbf{mIoU}   & \textbf{R1@0.3}  & \textbf{R1@0.5} & \textbf{R1@0.7} & \textbf{mIoU}   \\
            \midrule
            \multirow{2}{*}{Qwen3.5-0.8B}         & Greedy                           & 73.9                                       & 53.8                                      & 29.5            & 49.8            & 74.8             & 58.6            & 43.5            & 57.0            \\
                                                  & NuMD                             & 76.2 \gain{2.3}                            & 55.1 \gain{1.3}                           & 30.9 \gain{1.4} & 52.2 \gain{2.4} & 82.3 \gain{7.5}  & 64.9 \gain{6.3} & 47.3 \gain{3.8} & 61.8 \gain{4.8} \\
            \cmidrule(lr){2-10}
            \multirow{2}{*}{Qwen3.5-2B}           & Greedy                           & 72.5                                       & 52.2                                      & 28.8            & 48.8            & 75.9             & 63.0            & 48.7            & 59.8            \\
                                                  & NuMD                             & 78.0 \gain{5.5}                            & 58.8 \gain{6.6}                           & 34.8 \gain{6.0} & 53.5 \gain{4.7} & 83.3 \gain{7.4}  & 69.7 \gain{6.7} & 54.4 \gain{5.7} & 65.1 \gain{5.3} \\
            \cmidrule(lr){2-10}
            \multirow{2}{*}{Qwen3.5-4B (main)}    & Greedy                           & 83.8                                       & 71.3                                      & 50.8            & 61.8            & 83.4             & 71.8            & 56.7            & 66.9            \\
                                                  & NuMD                             & 85.5 \gain{1.7}                            & 74.5 \gain{3.2}                           & 52.6 \gain{1.8} & 63.7 \gain{1.9} & 86.4 \gain{3.0}  & 72.8 \gain{1.0} & 57.8 \gain{1.1} & 68.6 \gain{1.7} \\
            \cmidrule(lr){2-10}
            \multirow{2}{*}{Qwen3.5-9B}           & Greedy                           & 82.0                                       & 67.3                                      & 42.8            & 58.2            & 78.3             & 66.6            & 53.3            & 63.7            \\
                                                  & NuMD                             & 84.8 \gain{2.8}                            & 72.1 \gain{4.8}                           & 50.9 \gain{8.1} & 62.3 \gain{4.1} & 84.5 \gain{6.2}  & 70.6 \gain{4.0} & 56.7 \gain{3.4} & 67.1 \gain{3.4} \\
            \cmidrule(lr){2-10}
            \multirow{2}{*}{Qwen3.5-27B}          & Greedy                           & 84.8                                       & 74.3                                      & 55.7            & 64.4            & 69.6             & 58.3            & 47.9            & 58.2            \\
                                                  & NuMD                             & 87.1 \gain{2.3}                            & 77.5 \gain{3.2}                           & 59.6 \gain{3.9} & 66.8 \gain{2.4} & 76.0 \gain{6.4}  & 62.5 \gain{4.2} & 50.7 \gain{2.8} & 61.8 \gain{3.6} \\
            \midrule
            \multirow{2}{*}{Qwen3-VL-2B-Instruct} & Greedy                           & 79.4                                       & 65.3                                      & 41.1            & 56.5            & 76.0             & 61.1            & 45.4            & 57.9            \\
                                                  & NuMD                             & 83.1 \gain{3.7}                            & 69.2 \gain{3.9}                           & 45.1 \gain{4.0} & 59.5 \gain{3.0} & 79.8 \gain{3.8}  & 64.6 \gain{3.5} & 47.2 \gain{1.8} & 60.6 \gain{2.7} \\
            \cmidrule(lr){2-10}
            \multirow{2}{*}{Qwen3-VL-4B-Instruct} & Greedy                           & 79.0                                       & 60.2                                      & 32.0            & 52.9            & 75.3             & 63.7            & 48.6            & 60.0            \\
                                                  & NuMD                             & 81.6 \gain{2.6}                            & 66.2 \gain{6.0}                           & 38.6 \gain{6.6} & 56.6 \gain{3.7} & 79.7 \gain{4.4}  & 66.0 \gain{2.3} & 51.5 \gain{2.9} & 62.5 \gain{2.5} \\
            \midrule
            \multirow{2}{*}{InternVL3.5-2B}       & Greedy                           & 41.9                                       & 26.6                                      & 12.6            & 28.4            & 28.5             & 15.7            & 7.2             & 19.6            \\
                                                  & NuMD                             & 52.4 \gain{10.5}                           & 33.6 \gain{7.0}                           & 15.9 \gain{3.3} & 34.8 \gain{6.4} & 40.1 \gain{11.6} & 22.8 \gain{7.1} & 9.1 \gain{1.9}  & 26.3 \gain{6.7} \\
            \cmidrule(lr){2-10}
            \multirow{2}{*}{InternVL3.5-4B}       & Greedy                           & 44.8                                       & 27.9                                      & 13.6            & 30.7            & 33.8             & 19.5            & 9.0             & 23.2            \\
                                                  & NuMD                             & 49.7 \gain{4.9}                            & 31.6 \gain{3.7}                           & 14.7 \gain{1.1} & 33.0 \gain{2.3} & 37.1 \gain{3.3}  & 20.3 \gain{0.8} & 10.3 \gain{1.3} & 25.6 \gain{2.4} \\
            \bottomrule
        \end{tabular}
    \end{adjustbox}
    \caption{Generalization of NuMD across backbone scales and families with the default configuration and no per-model tuning. The Qwen3.5-4B rows are repeated from the main paper for reference.}
    \label{tab:supp_backbone}
\end{table*}

\section{Generalization across Backbone Scales and Families}
\label{sec:supp_reliability}
NuMD modifies only the decoding procedure, so it should transfer across model scales and families. We apply NuMD without any tuning, keeping $n=32$ and $T=1.0$, to eight additional backbones that span three model families and sizes from 0.8B to 27B parameters, evaluated on the full evaluation sets of Charades-STA and QVHighlights. The numerical subset $\mathcal{S}$ is re-enumerated for each tokenizer under the character rule of \Cref{sec:supp_tokens}, which yields 264 tokens for the Qwen3.5 family~\cite{Qwen35Omni_2026} and 252 for Qwen3-VL~\cite{Qwen3_VL} and InternVL3.5~\cite{internvl35_2025}, and reduces the adaptation to remapping token ids. The parsing rules are shared unchanged, and no other component changes.
\Cref{tab:supp_backbone} reports all four metrics for greedy decoding and NuMD on every backbone. NuMD improves every backbone on both benchmarks and on every metric, with mIoU gains between 2.3\% and 6.7\%, so the mechanism it exploits is a property of timestamp decoding in current MLLMs rather than of one particular model. The gains at the strictest threshold are often the largest, reaching 8.1\% on R1@0.7 for Qwen3.5-9B on Charades-STA, consistent with the observation in \Cref{sec:supp_sweeps} that finer localization benefits most from recovering the shape of the implicit distribution. The single largest gains appear on the weakest greedy baseline, InternVL3.5-2B, with 6.4\% and 6.7\% on mIoU, consistent with Proposition~1 of the main paper: a less confident model spreads its implicit distribution more widely, which can open a larger gap between the mode and the Bayes-optimal interval. The relationship is a tendency rather than a strict law, as baseline strength alone does not order the gains across backbones (for instance InternVL3.5-4B has a comparably weak baseline yet a smaller gain). Zero-shot grounding ability is itself not monotone in scale for backbones not trained for the task: Qwen3.5-27B is the strongest backbone on Charades-STA (64.4 mIoU) yet the weakest of the $\ge$4B Qwen3.5 models on QVHighlights (58.2 mIoU, against 66.9 at 4B). The cause is placement rather than interval width: the two models emit almost identically sized greedy intervals on QVHighlights (median span 17--18\% of the video for both, matching the 16.9\% target median of \Cref{sec:supp_datasets}, with the 27B if anything slightly narrower), yet among predictions narrower than 20\% of the video the 27B scores 13.4\% on mIoU below the 4B (53.8 vs.\ 67.1). Its greedy point estimate is therefore mislocated rather than miscalibrated in scale, a distinct way for the mode to be a poor summary of the distribution. This is nonetheless the regime NuMD is designed for: among the $\ge$4B Qwen3.5 backbones the weakest QVHighlights baseline receives the largest NuMD gain (+6.4 R1@0.3 and +3.6 mIoU on the 27B model, against +3.0 and +1.7 at 4B), consistent with the greedy mode being most misplaced on the benchmark where this backbone is weakest. The probability mass on $\mathcal{S}$ at timestamp positions ranges from 98.9\% to 100\% across the eight additional backbones, so the constrained proposal remains nearly lossless throughout.

\section{Complete Experimental Results}
\label{sec:supp_results}

\subsection{Ablation on an Additional Benchmark}
\label{sec:supp_ablation_tacos}
The main paper ablates NuMD on ActivityNet Captions. To confirm that the conclusions are not specific to one benchmark, we repeat the ablation on a 1{,}000-query subset of TACoS, whose ground-truth intervals cover only 8.7\% of the video on average and therefore stress the aggregation rule hardest. \Cref{tab:supp_ablation_tacos} shows the same qualitative pattern as the main text, with the two extremes amplified: the costliest variant is costlier and the cheapest is cheaper. Replacing the expected-utility objective with a weighted average of endpoints costs 14.9\% on mIoU and drops R1@0.7 to 12.8, far below the greedy baseline of 24.2 on this subset, because averaging drags predictions into the long gaps between short target intervals. Likelihood weighting loses 3.1\%, the greedy anchor remains a defensive component at 0.1\%, and candidate selection loses 1.1\%. The pattern confirms that the largest losses come from departing furthest from the expected-utility objective, and that this effect grows exactly where the metric geometry is least forgiving.

\begin{table}[htbp]
    \centering
    \begin{adjustbox}{width=0.47\textwidth}
        \begin{tabular}{l | c c c c c}
            \toprule
            \textbf{Variant}                 & \textbf{R1@0.3} & \textbf{R1@0.5} & \textbf{R1@0.7} & \textbf{mIoU} & $\Delta$ \\
            \midrule
            NuMD (full)                      & \textbf{52.8}   & \textbf{40.1}   & \textbf{26.9}   & \textbf{38.0} & --       \\
            \midrule
            uniform $\to$ likelihood weights & 48.3            & 36.6            & 24.4            & 34.9          & $-$3.1   \\
            w/o greedy anchor                & 52.6            & 39.9            & 26.7            & 37.9          & $-$0.1   \\
            w/o token constraint             & 50.6            & 38.4            & 25.6            & 36.3          & $-$1.7   \\
            \midrule
            grid $\to$ candidate select      & 51.5            & 39.0            & 26.1            & 36.9          & $-$1.1   \\
            grid $\to$ weighted average      & 38.7            & 25.2            & 12.8            & 23.1          & $-$14.9  \\
            \bottomrule
        \end{tabular}
    \end{adjustbox}
    \caption{Ablation study on a 1{,}000-query subset of TACoS. The layout follows the ablation table of the main paper.}
    \label{tab:supp_ablation_tacos}
\end{table}

\subsection{Full Results of the Path and Temperature Sweeps}
\label{sec:supp_sweeps}
\Cref{fig:analysis} of the main paper plots mIoU for the path-count and temperature sweeps on 1{,}000-query subsets. \Cref{tab:supp_nsweep,tab:supp_tsweep} list the underlying numbers for all four metrics. Beyond the observations of the main text, the tables show that the stricter thresholds benefit more from additional paths, with the relative gain from $n=1$ to $n=32$ on ActivityNet Captions reaching 15\% at R1@0.3 and 19\% at R1@0.7, since finer localization depends more on how well the sample set resolves the shape of the implicit distribution. They also show that the corrected and uniform estimators agree on every metric at $T=1.0$, as they must by construction, while the likelihood-weighted estimator remains nearly flat in $T$ on all metrics, confirming that its ceiling comes from the objective rather than from the temperature.

\begin{table}[htbp]
    \centering
    \begin{adjustbox}{width=0.47\textwidth}
        \begin{tabular}{c | c c c c | c c c c}
            \toprule
            \multirow{2}{*}{$n$} & \multicolumn{4}{c|}{\textbf{Charades-STA}} & \multicolumn{4}{c}{\textbf{ActivityNet Captions}}                                                                                                         \\
                                 & \textbf{R1@0.3}                            & \textbf{R1@0.5}                                   & \textbf{R1@0.7} & \textbf{mIoU} & \textbf{R1@0.3} & \textbf{R1@0.5} & \textbf{R1@0.7} & \textbf{mIoU} \\
            \midrule
            1                    & 83.0                                       & 70.9                                              & 49.9            & 61.4          & 59.3            & 42.5            & 26.2            & 43.9          \\
            2                    & 83.9                                       & 72.3                                              & 50.8            & 62.6          & 62.0            & 44.9            & 27.6            & 45.6          \\
            4                    & 84.1                                       & 72.6                                              & 51.1            & 62.7          & 63.3            & 46.0            & 28.5            & 46.4          \\
            8                    & 84.7                                       & 73.4                                              & 51.8            & 63.3          & 65.6            & 47.7            & 29.7            & 47.8          \\
            16                   & 85.2                                       & 74.0                                              & 52.2            & 63.6          & 66.7            & 48.5            & 30.3            & 48.3          \\
            32                   & 85.5                                       & 74.4                                              & 52.7            & 63.8          & 68.0            & 49.5            & 31.2            & 49.1          \\
            64                   & 85.3                                       & 74.4                                              & 52.5            & 63.6          & 68.1            & 49.4            & 31.1            & 49.1          \\
            \bottomrule
        \end{tabular}
    \end{adjustbox}
    \caption{Path-count sweep at $T=1.0$ on 1{,}000-query subsets. mIoU matches \Cref{fig:analysis} of the main paper.}
    \label{tab:supp_nsweep}
\end{table}

\begin{table}[htbp]
    \centering
    \begin{adjustbox}{width=0.47\textwidth}
        \begin{tabular}{l c | c c c c}
            \toprule
            \textbf{Estimator}          & $T$ & \textbf{R1@0.3} & \textbf{R1@0.5} & \textbf{R1@0.7} & \textbf{mIoU} \\
            \midrule
            \multirow{5}{*}{Corrected}  & 0.3 & 62.4            & 45.2            & 28.7            & 45.7          \\
                                        & 0.5 & 63.5            & 46.0            & 29.3            & 46.4          \\
                                        & 0.7 & 66.9            & 48.8            & 30.7            & 48.5          \\
                                        & 1.0 & 68.0            & 49.5            & 31.2            & 49.1          \\
                                        & 1.3 & 67.4            & 49.0            & 30.9            & 48.8          \\
            \midrule
            \multirow{5}{*}{Uniform}    & 0.3 & 62.3            & 45.1            & 28.6            & 45.7          \\
                                        & 0.5 & 63.4            & 45.8            & 29.2            & 46.3          \\
                                        & 0.7 & 65.2            & 47.6            & 29.9            & 47.2          \\
                                        & 1.0 & 68.0            & 49.5            & 31.2            & 49.1          \\
                                        & 1.3 & 67.2            & 48.8            & 30.8            & 48.7          \\
            \midrule
            \multirow{5}{*}{Likelihood} & 0.3 & 62.2            & 45.0            & 28.6            & 45.6          \\
                                        & 0.5 & 62.9            & 45.5            & 28.9            & 46.1          \\
                                        & 0.7 & 63.0            & 45.6            & 29.0            & 46.2          \\
                                        & 1.0 & 63.1            & 45.7            & 29.0            & 46.3          \\
                                        & 1.3 & 62.5            & 45.1            & 28.7            & 45.8          \\
            \bottomrule
        \end{tabular}
    \end{adjustbox}
    \caption{Temperature sweep on a 1{,}000-query subset of ActivityNet Captions. mIoU matches \Cref{fig:analysis} of the main paper. At $T=1.0$ the corrected and uniform rows coincide by construction.}
    \label{tab:supp_tsweep}
\end{table}

\section{Additional Studies}
\label{sec:supp_additional}

\subsection{Sensitivity to the Truncation Constant and Grid Resolution}
\label{sec:supp_sensitivity}
The truncation constant $c$ and the grid resolution are the two hyperparameters of NuMD that the main paper fixes without ablation. We sweep both on the 1{,}000-query ActivityNet Captions subset. The truncation sweep runs at $T=1.3$, where the weights are non-trivial, since at $T=1$ truncation is the identity. \Cref{tab:supp_sensitivity} shows a wide plateau in both cases. Accuracy varies by at most 0.3\% on mIoU for $c$ between 0.5 and 8, the default $c=1$ sits on the plateau, and removing truncation entirely costs 0.2\%, consistent with the variance-control role discussed in \Cref{rem:truncation}. For the grid, accuracy is flat from $200 \times 200$ down to $32 \times 32$ and degrades below that, as the discretization becomes coarser than the smoothness scale of $\hat{J}_n$, which is the regime where the $L\delta$ term of \Cref{rem:grid} begins to bind. The search time increases with the grid resolution yet stays below 20 ms per query at the default, matching the cost reported in \Cref{sec:supp_hyper}.

\begin{table}[htbp]
    \centering
    \begin{adjustbox}{width=0.47\textwidth}
        \begin{tabular}{l | c c c c c c}
            \toprule
            $c$            & 0.5  & 1.0 (default) & 2    & 4    & 8    & $\infty$      \\
            \midrule
            mIoU           & 48.5 & 48.8          & 48.8 & 48.7 & 48.7 & 48.6          \\
            \bottomrule
            \toprule
            Grid (per dim) & 8    & 16            & 32   & 64   & 128  & 200 (default) \\
            \midrule
            mIoU           & 48.0 & 48.7          & 49.0 & 49.1 & 49.1 & 49.1          \\
            Time (ms)      & 0.4  & 0.9           & 2.1  & 5.6  & 12.4 & 19.2          \\
            \bottomrule
        \end{tabular}
    \end{adjustbox}
    \caption{Sensitivity sweeps on the 1{,}000-query ActivityNet Captions subset. Top, truncation constant at $T=1.3$. Bottom, grid resolution at $T=1.0$, with the wall-clock time of the grid search.}
    \label{tab:supp_sensitivity}
\end{table}

\subsection{Effective Sample Size in Practice}
\label{sec:supp_ess}
\Cref{sec:supp_rate} shows that the practical convergence rate of the estimator is governed by the effective sample size $n_{\mathrm{eff}} = (\sum_i w_i)^2 / \sum_i w_i^2$. \Cref{tab:supp_ess} reports its distribution over the 1{,}000-query ActivityNet Captions subset along the temperature sweep. At $T=1.0$ the weights are uniform and $n_{\mathrm{eff}}$ equals $n=32$ identically. Away from the default it decreases yet stays far from degeneracy, with a median of 13.5 even at $T=0.3$. The range $0.7 \leq T \leq 1.3$, over which the main paper finds the corrected estimator within one point of its optimum, is exactly the range where the median $n_{\mathrm{eff}}$ stays above 23, so the theoretical rate and the observed robustness band agree.

\begin{table}[htbp]
    \centering
    \begin{adjustbox}{width=0.4\textwidth}
        \begin{tabular}{l | c c c c c}
            \toprule
            $T$             & 0.3  & 0.5  & 0.7  & 1.0  & 1.3  \\
            \midrule
            Mean            & 14.2 & 19.6 & 25.1 & 32.0 & 23.8 \\
            Median          & 13.5 & 19.1 & 24.7 & 32.0 & 23.2 \\
            10th percentile & 9.4  & 14.0 & 20.3 & 32.0 & 18.1 \\
            \bottomrule
        \end{tabular}
    \end{adjustbox}
    \caption{Effective sample size over the temperature sweep on the 1{,}000-query ActivityNet Captions subset, $n=32$.}
    \label{tab:supp_ess}
\end{table}

\section{Qualitative Case Studies}
\label{sec:supp_cases}

The tables above establish that NuMD raises accuracy, but they say nothing about the shape of the implicit temporal distribution behind any one prediction, and that distribution is the object the method actually works on. This section opens up six individual queries.

The six are not a random draw from the test sets, and we give the selection rule so that the figures are read for what they are. We first kept every query on which NuMD gained at least $0.20$ IoU over greedy decoding while itself reaching $0.55$, with the greedy prediction below $0.45$, at least $28$ of the $33$ decoded paths parsing successfully, and a standard deviation above one second in both sampled endpoints. Those thresholds isolate queries where the two decoders visibly disagree and where enough paths survive for a distribution to be worth drawing at all. We then grouped the survivors by how badly greedy decoding had failed and took a spread across the resulting groups and across both datasets, which is why ActivityNet Captions supplies four of the six. Ten queries came through this procedure and the six shown here were chosen from them. The figures therefore illustrate a mechanism and do not measure how often it fires. For that, \Cref{sec:supp_results} gives the rates over full test sets and \Cref{sec:supp_ablation_tacos} reports what is lost when the mechanism is switched off.

Each figure holds two views of one query, with the clip, the query text and the IoU attained by greedy decoding and by NuMD named in the header above both panels. The left panel is a timeline of the clip. Every sampled decoding path takes one row, drawn from its start time to its end time and shaded by its normalized weight $\tilde{w}_i$, so a darker and heavier bar carries more of the mass. The ground-truth interval sits at the bottom of the panel and the two predictions sit at the top. Where a prediction or a sampled path runs past the end of the clip, the axis follows it into the shaded region instead of cutting it off, since a timestamp the video cannot contain is precisely what several of these cases turn on.

The right panel is the expected-utility surface $\hat{J}_n(s,e)$ of \Cref{eq:is_estimator} of the main paper, evaluated over every candidate interval $(s,e)$. NuMD returns the maximizer of this surface, marked by the green diamond, so the left panel shows the evidence and the right panel shows the decision drawn from it. Two features of the panel need naming. The grey wedge below the diagonal is the region $s \geq e$, which no interval can occupy. The plotted window covers the range NuMD searches, which the aggregation grid of \Cref{sec:supp_hyper} bounds by the duration of the clip, so paths ending well beyond that bound fall outside the frame. Those paths appear as hollow triangles pinned to the edge they leave through and are counted above the panel, and they still enter the surface at full weight.

\begin{figure*}[p]
    \centering
    \includegraphics[width=\textwidth]{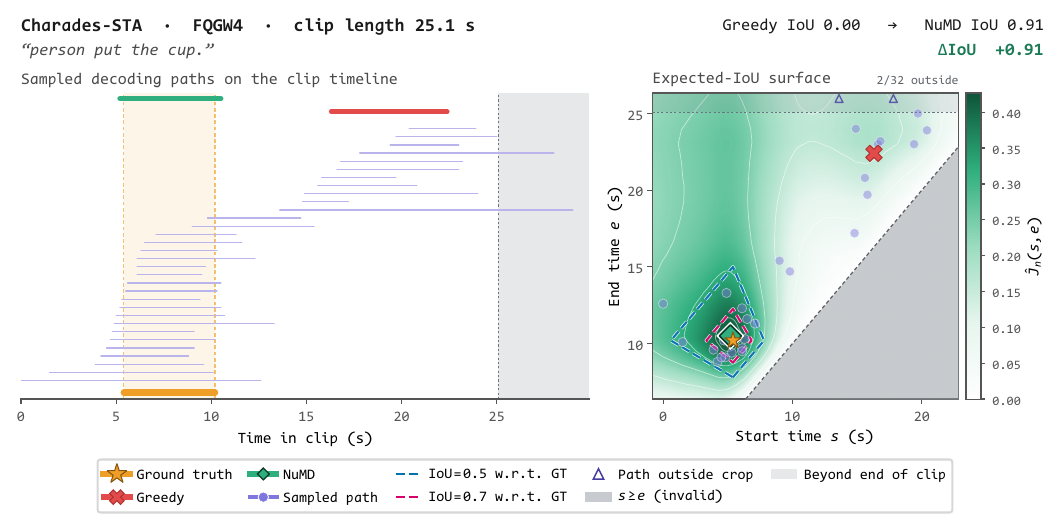}
    \caption{Charades-STA, clip \texttt{FQGW4}. Greedy decoding returns $[16.3, 22.4]$, a window that does not overlap the ground truth $[5.4, 10.2]$ at all (IoU $0.00$), while the sampled paths concentrate on the earlier part of the clip where the event actually occurs. The expected-IoU surface therefore peaks near the true interval rather than near the greedy one, and NuMD returns $[5.2, 10.5]$ (IoU $0.91$). The greedy output is the most probable token sequence, but it is not where the model's probability mass over intervals lies.}
    \label{fig:supp_case1}
\end{figure*}

\begin{figure*}[p]
    \centering
    \includegraphics[width=\textwidth]{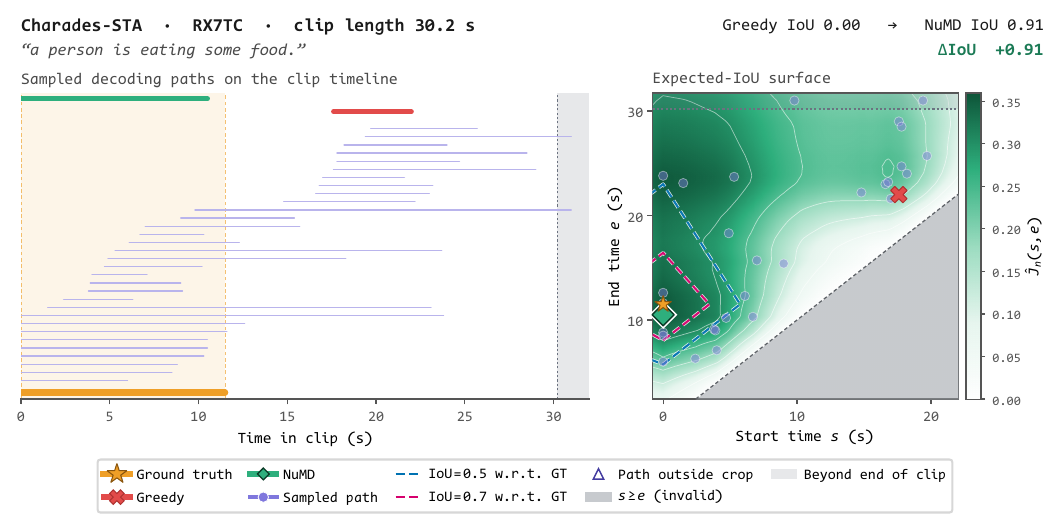}
    \caption{Charades-STA, clip \texttt{RX7TC}. The same pattern as \Cref{fig:supp_case1}, with greedy decoding returning $[17.6, 22.0]$ against a ground truth of $[0.0, 11.5]$ (IoU $0.00$) and NuMD returning $[0.0, 10.5]$ (IoU $0.91$). Every sampled path stays inside the clip and inside the plotted crop of the surface here, so both panels show the complete sample set. The paths spread broadly yet are clearly centred on the first half of the clip, and the surface inherits that shape.}
    \label{fig:supp_case2}
\end{figure*}

\begin{figure*}[p]
    \centering
    \includegraphics[width=\textwidth]{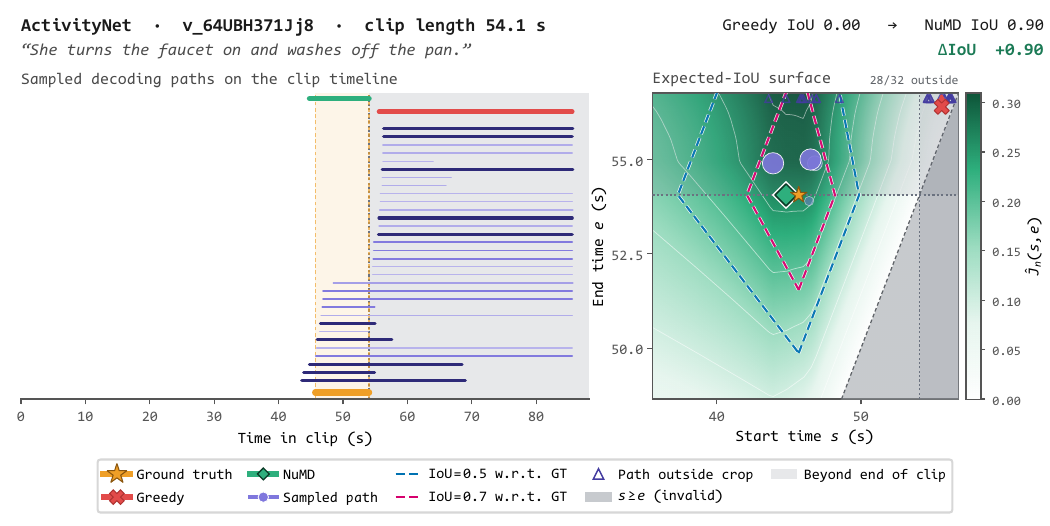}
    \caption{ActivityNet Captions, video \texttt{v\_64UBH371Jj8} ($54.1$\,s). Greedy decoding returns $[55.6, 85.6]$, an interval that lies entirely after the end of the video and therefore scores IoU $0.00$ against the ground truth $[45.68, 54.06]$. Token-level likelihood offers no mechanism to reject such a timestamp, because the numerical value of the emitted digits is never compared against the clip's duration. The sampled paths still place mass on intervals ending inside the video, and NuMD returns $[44.8, 54.06]$ (IoU $0.90$).}
    \label{fig:supp_case4}
\end{figure*}

\begin{figure*}[p]
    \centering
    \includegraphics[width=\textwidth]{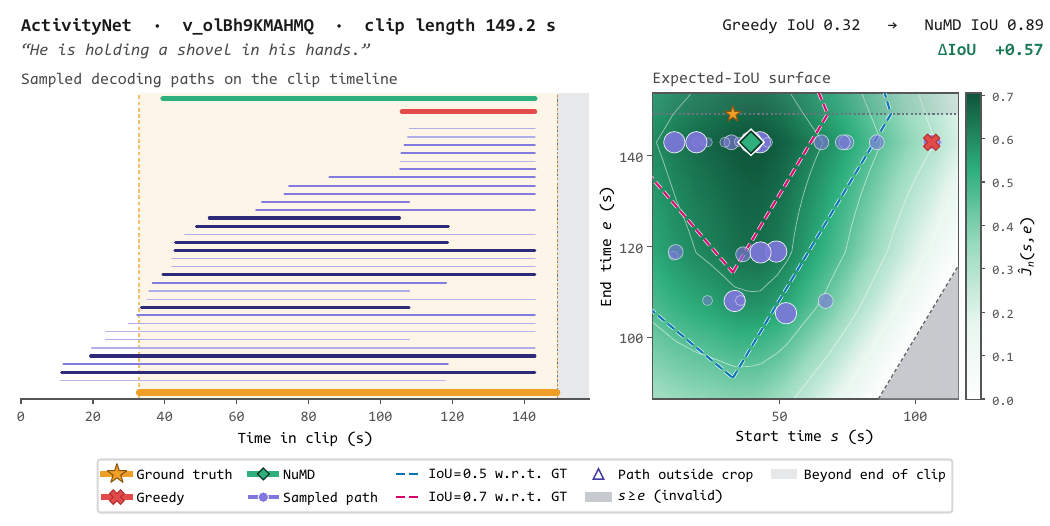}
    \caption{ActivityNet Captions, video \texttt{v\_olBh9KMAHMQ} ($149.2$\,s). The ground truth $[32.8, 149.2]$ covers most of the video, whereas greedy decoding returns the much later and shorter $[106.0, 143.0]$ (IoU $0.32$). This query has the widest spread of sampled start times among the six cases, and the ridge of the expected-IoU surface reaches start times far earlier than the greedy one. Maximizing over that surface yields $[39.5, 143.0]$ (IoU $0.89$). The gain here comes from the shape of the distribution rather than from any single sampled path.}
    \label{fig:supp_case5}
\end{figure*}

Two distinct failure modes account for the six queries. \Cref{fig:supp_case1,fig:supp_case2,fig:supp_case5} show the first, in which greedy decoding emits a perfectly well-formed timestamp that names the wrong stretch of video while most of the sampled paths gather somewhere else entirely. The most probable token sequence and the region holding most of the interval-level probability have come apart, which is the situation Proposition~1 constructs. \Cref{fig:supp_case4} is the extreme form of the same failure, where the timestamp names a stretch the clip does not contain at all, running from $55.6$ to $85.6$\,s on a clip of $54.1$\,s. Overlap-based evaluation punishes such a prediction severely, yet nothing in token-level likelihood maximization forbids it, because the decoder scores the digits it emits and never the quantity those digits jointly denote.

\begin{figure*}[p]
    \centering
    \includegraphics[width=\textwidth]{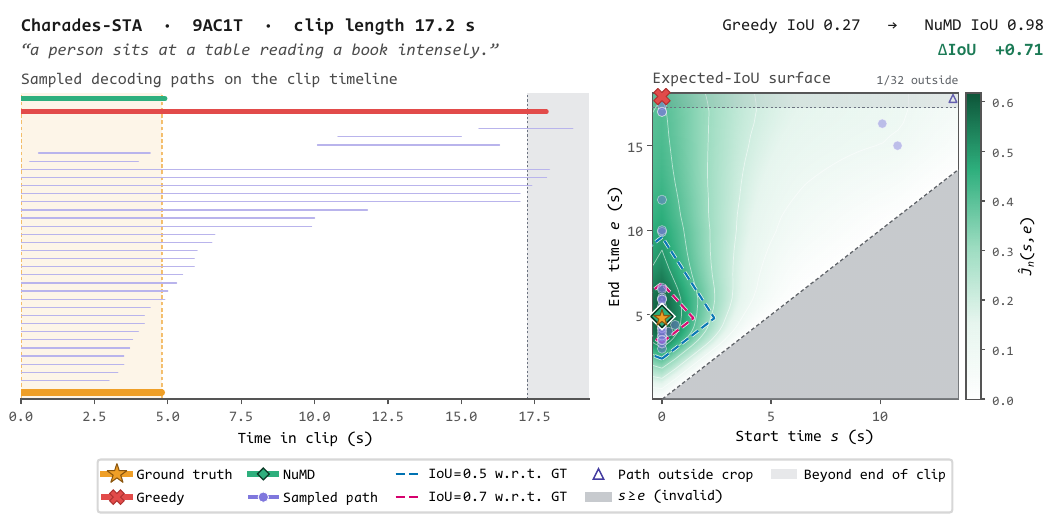}
    \caption{Charades-STA, clip \texttt{9AC1T} ($17.2$\,s). Greedy decoding begins in the right place and then keeps going, returning $[0.0, 17.9]$ against a ground truth of $[0.0, 4.8]$ and so covering the entire clip for an IoU of $0.27$. The error is the length of the interval rather than its position, which is why trimming the prediction back to the clip boundary buys almost nothing and leaves the IoU at $0.28$. Most of the sampled paths end within the first six seconds, the surface peaks in that corner, and NuMD returns $[0.0, 4.9]$ for an IoU of $0.98$.}
    \label{fig:supp_case3}
\end{figure*}

\begin{figure*}[p]
    \centering
    \includegraphics[width=\textwidth]{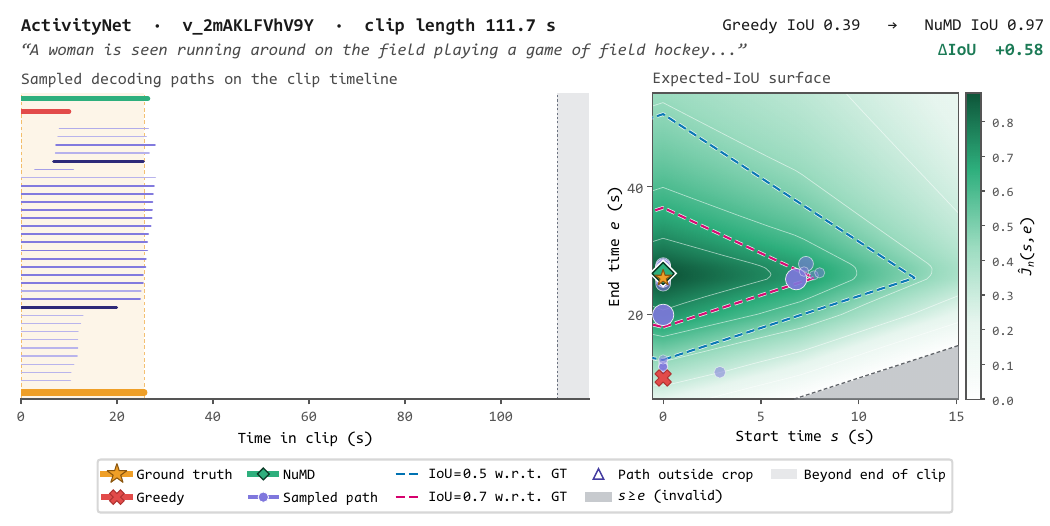}
    \caption{ActivityNet Captions, video \texttt{v\_2mAKLFVhV9Y} ($111.7$\,s), where the event fills only the first quarter of a long clip. Greedy decoding returns $[0.0, 10.0]$, starting correctly but ending far too early against the ground truth $[0.0, 25.7]$, for an IoU of $0.39$. The end of the clip plays no part here, since the greedy interval sits well inside it and every sampled path does too, so whatever corrects the prediction has to come from the distribution itself. Two thirds of the sampled end times fall between $20$ and $28$\,s, and the maximizer of the surface is $[0.0, 26.4]$ with an IoU of $0.97$.}
    \label{fig:supp_case6}
\end{figure*}

\Cref{fig:supp_case3,fig:supp_case6} show the second mode, in which greedy decoding locates the event correctly and then gets its extent wrong. Both predictions start within a fraction of a second of the true start, and both end times are badly off, one running to the end of a short clip when the event lasts under five seconds and the other stopping at ten seconds when the event runs to twenty-six. The sampled end times in each case cluster near the true one, so the surface is sharply peaked along the end-time axis and the maximizer lands close to the ground truth.

One alternative explanation deserves ruling out. A timestamp that overshoots the end of a clip could simply be trimmed to the clip length, and on a query such as \Cref{fig:supp_case3} that operation is available without any decoding machinery at all. It does not account for what these figures show. Clipping the greedy interval to the duration of the clip changes the IoU by at most $0.010$ on all six queries, and on \Cref{fig:supp_case4} it cannot help even in principle, since the greedy start already lies past the end of the clip and trimming collapses the interval to zero length.

What these six figures establish is narrow and specific. On queries of this kind the distribution NuMD marginalizes over is genuinely spread out rather than concentrated on the greedy answer, its mode and the interval maximizing expected IoU are different points, and the distance between those two points is large enough to account for the accuracy the method gains. Nothing here speaks to how common such queries are, which is a question only the aggregate results can answer.


\section{Dataset Details and Evaluation Protocol}
\label{sec:supp_datasets}
\Cref{tab:supp_datasets_stats} summarizes the five benchmarks. They span two orders of magnitude in video duration and differ sharply in how much of the video the target interval occupies, which is the diversity that the analysis of the main paper relies on.

\begin{table}[htbp]
    \centering
    \begin{adjustbox}{width=0.45\textwidth}
        \begin{tabular}{l c c c c c}
            \toprule
            \textbf{Dataset} & \textbf{Videos} & \textbf{Queries} & \textbf{Dur.\ (s)} & \textbf{GT (s)} & \textbf{GT/Dur.} \\
            \midrule
            Charades-STA     & 1{,}334         & 3{,}720          & 30                 & 7.8             & 27.1\%           \\
            ActivityNet      & 4{,}885         & 17{,}031         & 122                & 40.2            & 34.6\%           \\
            TACoS            & 25              & 4{,}001          & 403                & 31.9            & 8.7\%            \\
            QVHighlights     & 1{,}529         & 1{,}550          & 150                & 35.9            & 23.9\%           \\
            Ego4D-NLQ        & 415             & 4{,}552          & 548                & 10.7            & 2.2\%            \\
            \bottomrule
        \end{tabular}
    \end{adjustbox}
    \caption{Statistics of the evaluated benchmarks.}
    \label{tab:supp_datasets_stats}
\end{table}

All annotations follow the UniTime annotation release~\cite{Unitime}. We evaluate on the Charades-STA test split~\cite{Charades_STA}, the ActivityNet Captions evaluation annotations of that release~\cite{ActivityNet_Captions}, the TACoS test split~\cite{TACoS}, the QVHighlights validation split~\cite{QVHighlights}, and the Ego4D-NLQ validation split~\cite{Ego4D}.
QVHighlights annotates several relevant windows per query, and 34.2\% of the validation queries carry more than one window. We follow the single-prediction moment-retrieval protocol and keep every annotated window, scoring each prediction by its maximum IoU over the windows, and we do not evaluate the highlight-detection subtask. Measured on the longest window per query, the target covers a median of 16.9\% and a mean of 23.9\% of the 150-second video, with only 5.7\% of queries exceeding half the video, so the table entry reflects short, localized targets rather than whole-video spans. On every benchmark, a prediction from which no timestamp pair can be parsed falls back to the whole-video interval and is scored as such, so parse failures penalize accuracy instead of being excluded.

\end{document}